\RequirePackage{fix-cm}
\documentclass[10pt,twocolumn,letterpaper]{article}
\ifdefined\pdfminorversion\pdfminorversion=7\fi
\usepackage[pagenumbers]{cvpr}
\usepackage{colortbl}
\usepackage{microtype}
\usepackage{enumitem}
\setlist[itemize]{itemsep=1pt,parsep=0pt,topsep=3pt,partopsep=0pt}
\setlist[enumerate]{itemsep=1pt,parsep=0pt,topsep=3pt,partopsep=0pt}
\renewcommand{\paragraph}[1]{\par\addvspace{3pt plus 1pt minus .5pt}\noindent\textbf{#1}\hspace{.5em}}

\AtBeginDocument{%
  \setlength{\abovedisplayskip}{2pt plus 1pt minus 1pt}%
  \setlength{\belowdisplayskip}{2pt plus 1pt minus 1pt}%
  \setlength{\abovedisplayshortskip}{2pt plus 1pt}%
  \setlength{\belowdisplayshortskip}{2pt plus 1pt minus 1pt}%
}

\usepackage{algorithm}
\usepackage{algpseudocode}
\algrenewcommand{\algorithmicrequire}{\textbf{Input:}}
\algrenewcommand{\algorithmicensure}{\textbf{Output:}}
\usepackage{listings}

\makeatletter
\newcommand{\appendixcontents}{%
  \onecolumn
  \begingroup
    \ifdefined\nolinenumbers\nolinenumbers\fi
    \hypersetup{linktoc=all,linkcolor=black}%
    \setcounter{tocdepth}{2}%
    \parindent=0pt\relax
    {\centering\Large
      \textbf{\thetitle}\par
      \vspace{.5em}Supplementary Material\par}%
    \vspace{1.2em}%
    {\Large\scshape Appendix Contents\par}%
    \vspace{6pt}%
    \fontsize{11}{15.5}\selectfont
    \def\@dotsep{3.5}%
    \def\numberline##1{##1\hspace{1em}}%
    \def\l@section##1##2{\addvspace{4pt}{\bfseries\@dottedtocline{1}{0pt}{0pt}{##1}{##2}}}%
    \def\l@subsection{\@dottedtocline{2}{1.1em}{0pt}}%
    \pdfbookmark[0]{Supplementary Material}{suppcontents}%
    \@starttoc{toc}%
    \clearpage
  \endgroup
}
\makeatother

\definecolor{cvprblue}{rgb}{0.21,0.49,0.74}
\usepackage[breaklinks,colorlinks,allcolors=cvprblue]{hyperref}
\hypersetup{
  pdftitle={SphereShift-JEPA: Difficulty-Guided Spherical Mask Shifting for Panoramic Representation Learning},
  pdfauthor={Zhangyang Lu, Deyi Ji, Qi Zhu, Yan Wang, Tianrun Chen, Lanyun Zhu},
  bookmarksnumbered=true
}
\newcommand{\CodeLink}{\href{https://github.com/monolith-Epee/SphereShift-JEPA}{\mbox{\normalfont\small https://github.com/monolith-Epee/SphereShift-JEPA}}}
\title{SphereShift-JEPA: Difficulty-Guided Spherical Mask Shifting\\for Panoramic Representation Learning}
\author{
  Zhangyang Lu\textsuperscript{1}\quad
  Deyi Ji\textsuperscript{2}\quad
  Qi Zhu\textsuperscript{2}\quad
  Yan Wang\textsuperscript{3}\quad
  Tianrun Chen\textsuperscript{4}\quad
  Lanyun Zhu\textsuperscript{1\textdagger}\\[4pt]
  {\normalsize\textsuperscript{1}Tongji University\qquad
   \textsuperscript{2}University of Science and Technology of China}\\
  {\normalsize\textsuperscript{3}Beijing Jiaotong University\qquad
   \textsuperscript{4}Zhejiang University}\\[1pt]
  \strut
}
\makeatletter
\newcommand{\ps@correspondence}{%
  \ps@plain
  \def\@oddfoot{\normalfont
    \rlap{\small\textsuperscript{\textdagger}\,Corresponding author}%
    \hfil\thepage\hfil}%
  \let\@evenfoot\@oddfoot
}
\makeatother
\begin{document}
\maketitle
\thispagestyle{correspondence}
\addtocontents{toc}{\protect\setcounter{tocdepth}{-1}}
\begin{abstract}
Joint-Embedding Predictive Architectures (JEPAs) learn transferable visual representations through self-supervised prediction in latent space. However, conventional planar masking overlooks the spherical geometry and spatially varying prediction difficulty of 360\textdegree{} panoramas.  We find that, unlike the content-dependent difficulty patterns observed in ordinary images, panoramas with diverse scene contents and layouts exhibit a shared position-dependent difficulty structure. This structure persists when scene content is relocated through spherical rotations, yet evolves as training progresses, motivating adaptive rather than random target selection.
To capture this evolving structure, we aggregate historical latent prediction discrepancies across panoramas to construct a continuously updated spherical difficulty field. Based on this field, we propose SphereShift-JEPA, a geometry-aware self-supervised post-training framework that constructs spherical masks and uses local spherical gradients to guide mask shifting toward increasingly challenging regions. Extensive experiments demonstrate substantial improvements over equally post-trained I-JEPA, reducing depth RMSE by 25.2\% and surface normal MAE by 32.4\%. Our method also achieves improved seam continuity and high-latitude geometric robustness, with consistent gains on the unseen Stanford2D3D dataset.
Code is available at \CodeLink.
\end{abstract}

\section{Introduction}
\label{sec:intro}

\begin{figure}[!t]
  \centering
  \includegraphics[width=.92\columnwidth,trim=0 0 0 2pt,clip]{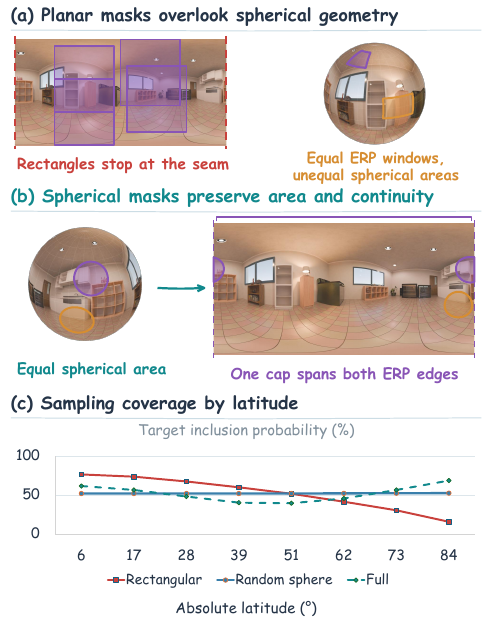}
  \caption{\textbf{Spherical geometry changes target sampling.}
  (a) Planar rectangles stop at the ERP seam; equal ERP windows cover different spherical areas.
  (b) Equal-radius spherical caps maintain their geometric scale and can span both ERP edges.
  (c) Rectangular mask sampling leads to insufficient sampling in high-latitude regions.
  Random spherical sampling balances coverage; the full method adapts target allocation during learning.}
  \label{fig:intro-overview}
\end{figure}

\begin{figure*}[!t]
  \centering
  \includegraphics[width=.93\textwidth,trim=0 2pt 0 16pt,clip]{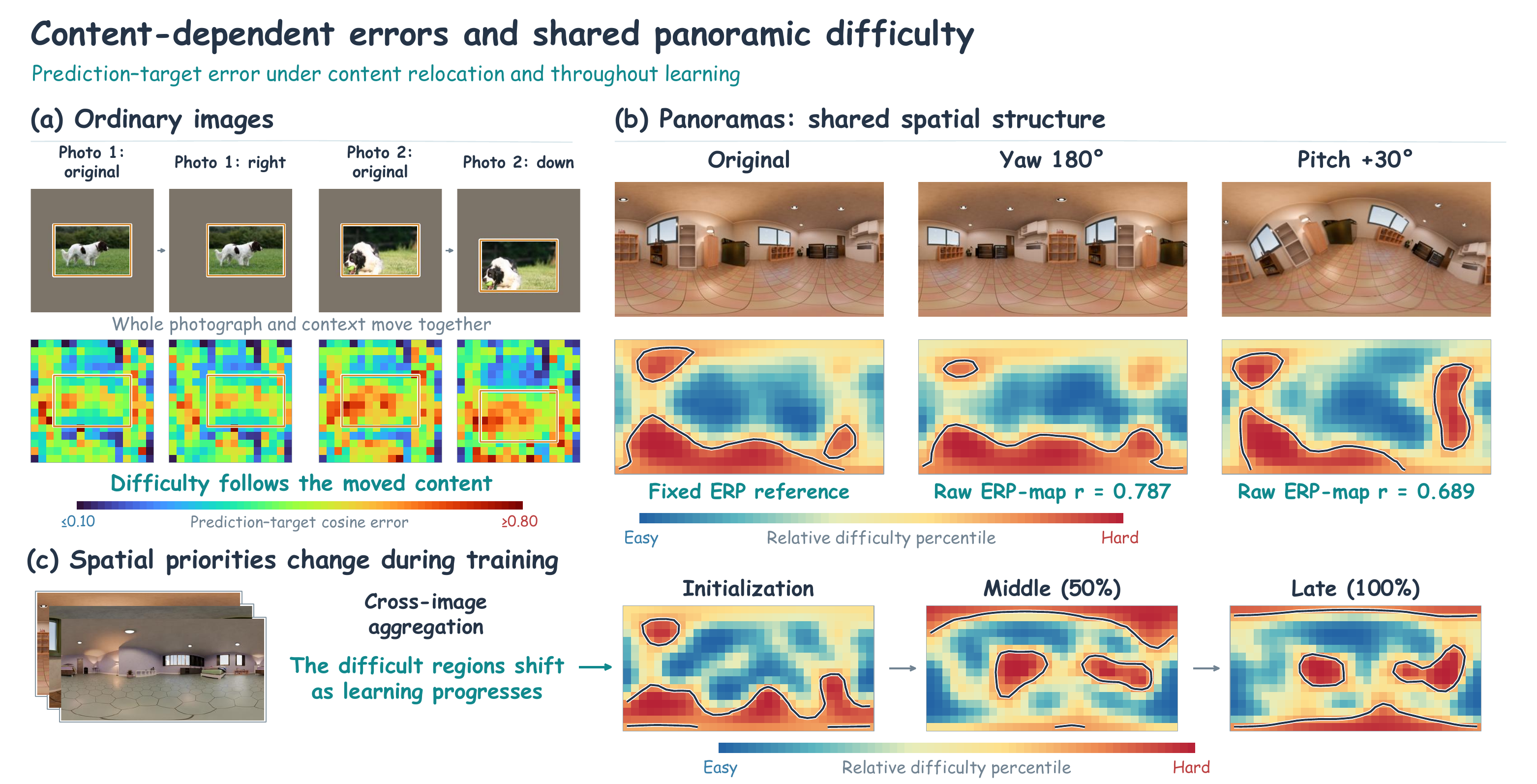}
  \caption{\textbf{Shared panoramic prediction difficulty evolves with learning.}
  (a) The difficulty of a typical image is strongly correlated with its content.
  (b) Fields aggregated from 2000 panoramas retain spatial structure after yaw and pitch rotations which change the position of the content.
  (c) Training process with a fixed spherical random mask reveals changing spatial priorities at initialization, 50\%, and 100\% progress.
  These observations motivate a continuously updated shared field that guides mask flow together with exploration.}
  \label{fig:intro-difficulty}
\end{figure*}

\looseness=-1
Joint-Embedding Predictive Architectures (JEPAs) have emerged as a promising paradigm for self-supervised visual representation learning, enabling the acquisition of transferable representations by predicting target features from visible context in latent space. Their success in conventional image and video understanding~\cite{Assran_2023_CVPR,bardes2024revisiting,assran2025vjepa2} suggests considerable potential for extending this paradigm to more diverse visual domains, particularly panoramic vision. Panoramic images provide comprehensive 360° visual observations~\cite{ai2025survey} that are valuable for applications such as embodied intelligence~\cite{fried2018speaker} and autonomous driving~\cite{payen2018eliminating}.
Recent advances in world modeling have further highlighted the importance of geometry-aware scene representations for interactive exploration~\cite{moxin2026moworld,song2026world}, controllable embodied simulation~\cite{bwm2026bwm}, and spatially consistent video generation~\cite{chen2026videorsi}.
These developments motivate us to explore how to leverage the rich spatial information and inherent geometric structure of panoramic images for visual representation learning.
Unlike conventional perspective images, panoramas are typically represented through equirectangular projection (ERP), which introduces distinctive spherical geometric properties~\cite{ai2025survey}. Therefore, adapting JEPA to panoramic images requires reconsidering how prediction targets are constructed and organized to account for their spherical geometry.

\phantomsection\label{par:intro-mask-geometry}
\looseness=-1
We observe that the planar rectangular masks used in the original I-JEPA~\cite{Assran_2023_CVPR} are not well suited to ERP panoramas. Specifically, latitude-dependent distortion causes equally sized image regions to cover different spherical areas in ERP panoramas, leading to uneven target coverage and insufficient sampling at high latitudes under the original JEPA's masking strategy. Moreover, the left and right sides of a panorama are spatially connected, but conventional rectangular masks cannot cross the image boundary to jointly cover these adjacent regions.  These limitations prevent the model from effectively learning spatial relationships in high-latitude regions and across the seam (Fig.~\ref{fig:intro-overview}), negatively affecting training effectiveness and stability.

\phantomsection\label{par:intro-difficulty-analysis}
\looseness=-1
Beyond spherical geometry, effective JEPA training on panoramic images also requires understanding how prediction difficulty is distributed across spatial locations. As illustrated in Fig.~\ref{fig:intro-difficulty}, we observe that prediction difficulty in conventional images is largely determined by image content, whereas panoramic images exhibit consistent spatial difficulty patterns across diverse scenes. Interestingly, these patterns remain largely unchanged under spherical rotations that alter the spatial arrangement of scene content, suggesting that panoramic prediction difficulty is closely associated with spatial position rather than scene content alone. Furthermore, we find that these difficulty patterns evolve throughout training, indicating that the regions most beneficial for learning may change over time. These observations reveal that the shared difficulty structure cannot be explained solely by the conventional assumption that high-latitude regions are more difficult due to spherical distortion. This motivates a dynamic target selection strategy that adapts to the evolving spatial distribution of prediction difficulty (see Appendix~\ref{app:difficulty_consistency} for further analysis).

\looseness=-1
Motivated by these findings, we propose SphereShift-JEPA (Fig.~\ref{fig:method-overview}), a JEPA-based self-supervised learning framework specially designed for geometry-aware and difficulty-adaptive panoramic representation learning. Specifically, we introduce a spherical masking strategy that accounts for the unique geometric properties of ERP panoramas, in which a dynamic difficulty modeling mechanism  is developed that aggregates historical prediction errors across panoramas, together with a difficulty-guided mask shifting mechanism that adaptively moves prediction targets toward challenging regions. Furthermore, we introduce an exploration and reliability control mechanism to ensure sufficient spatial coverage and stable mask adaptation. Together, these designs enable effective learning of spatial and geometric representations from panoramic images.

\looseness=-1
We evaluate SphereShift-JEPA on several downstream tasks, including panoramic depth estimation, surface normal prediction, and spherical geometric consistency. Under matched post-training budgets, our method achieves the largest performance gains and the best overall results on the primary depth and normal estimation metrics among the evaluated encoders. It also improves seam continuity and robustness at high latitudes, demonstrating its high effectiveness in learning panoramic representations. Furthermore, SphereShift-JEPA exhibits strong generalization to the unseen Stanford2D3D dataset~\cite{armeni2017stanford2d3d}.

Our main contributions are summarized as follows:

\begin{enumerate}
\item We reveal the spatial dependence and dynamic evolution of latent prediction difficulty in panoramic images.

\item We propose SphereShift-JEPA, a novel framework that combines spherical geometry with dynamic difficulty guidance for JEPA post-training on panoramic images.

\item Extensive experiments validate our method for panoramic spatial and geometric learning.
\end{enumerate}

\section{Related Work}
\label{sec:related_work}

\subsection{Joint-Embedding Predictive Architectures}
\label{sec:related_jepa}

\looseness=-1
Recent studies have extended JEPA through advances in target construction, sequential prediction, and latent representation regularization. I-JEPA~\cite{Assran_2023_CVPR} establishes this paradigm for image representation learning, while V-JEPA and V-JEPA 2 extend predictive learning to video representation and world modeling~\cite{bardes2024revisiting,assran2025vjepa2}. Subsequent studies improve JEPA from various perspectives, including target construction, sequential prediction, latent-space regularization, and dense representation learning, as explored by DMT-JEPA, DSeq-JEPA, seq-JEPA, Rectified LpJEPA, and V-JEPA 2.1~\cite{mo2024dmtjepa,he2026dseqjepa,ghaemi2025seqjepa,mo2024cjepa,balestriero2025lejepa,kuang2026rectifiedlpjepa,murlabadia2026vjepa2_1}. Related work further extends predictive representation learning to domain-specific masking and diverse modalities~\cite{lang2026maskwhatmatters,fei2023ajepa,saito2025pointjepa,thimonier2025tjepa,chen2025vljepa}. Despite these advances, these image and video formulations do not explicitly account for the spherical geometry of equirectangular projection (ERP) panoramas when organizing context and target regions, leaving the adaptation of JEPA's latent prediction mechanism to panoramic geometry an open research direction.

\subsection{Panoramic Vision}
\label{sec:related_panoramic}

\looseness=-1
Geometry-aware architectures address panoramic distortion through spherical sampling and attention~\cite{Coors_2018_ECCV,shen2022panoformer}, while projection-based methods fuse ERP/cubemap features or tangent-view estimates~\cite{Wang_2020_CVPR,jiang2021unifuse,li2022omnifusion,rey2022360monodepth}. Panoramic self-supervision exploits view reconstruction and geometric or distortion-aware consistency for depth, relative pose, and semantic segmentation~\cite{wang2023bifusepp,zhuang2023spdet,Tu_2024_CVPR,Tan_2025_WACV}. Foundation-model transfer spans perspective-depth distillation, panoramic data construction with spherical adaptation, and multi-view reconstruction and reprojection~\cite{wang2024depthanywhere,Cao_2025_CVPR,li2026da2,Yuan_2026_CVPR,bozic2026pager}. Panoramic benchmarks assess cross-dataset depth accuracy~\cite{albanis2021pano3d}, seam continuity, and polar distortion~\cite{shen2022panoformer}. However, existing panoramic approaches primarily rely on task-specific architectures and objectives or transfer pretrained foundation models, while the potential of latent predictive learning paradigms such as JEPA for panoramic representation learning remains largely unexplored.

\section{Method}
\label{sec:method}
\begin{figure*}[!t]
  \centering
  \includegraphics[width=.93\textwidth,trim=0 0 0 12pt,clip]{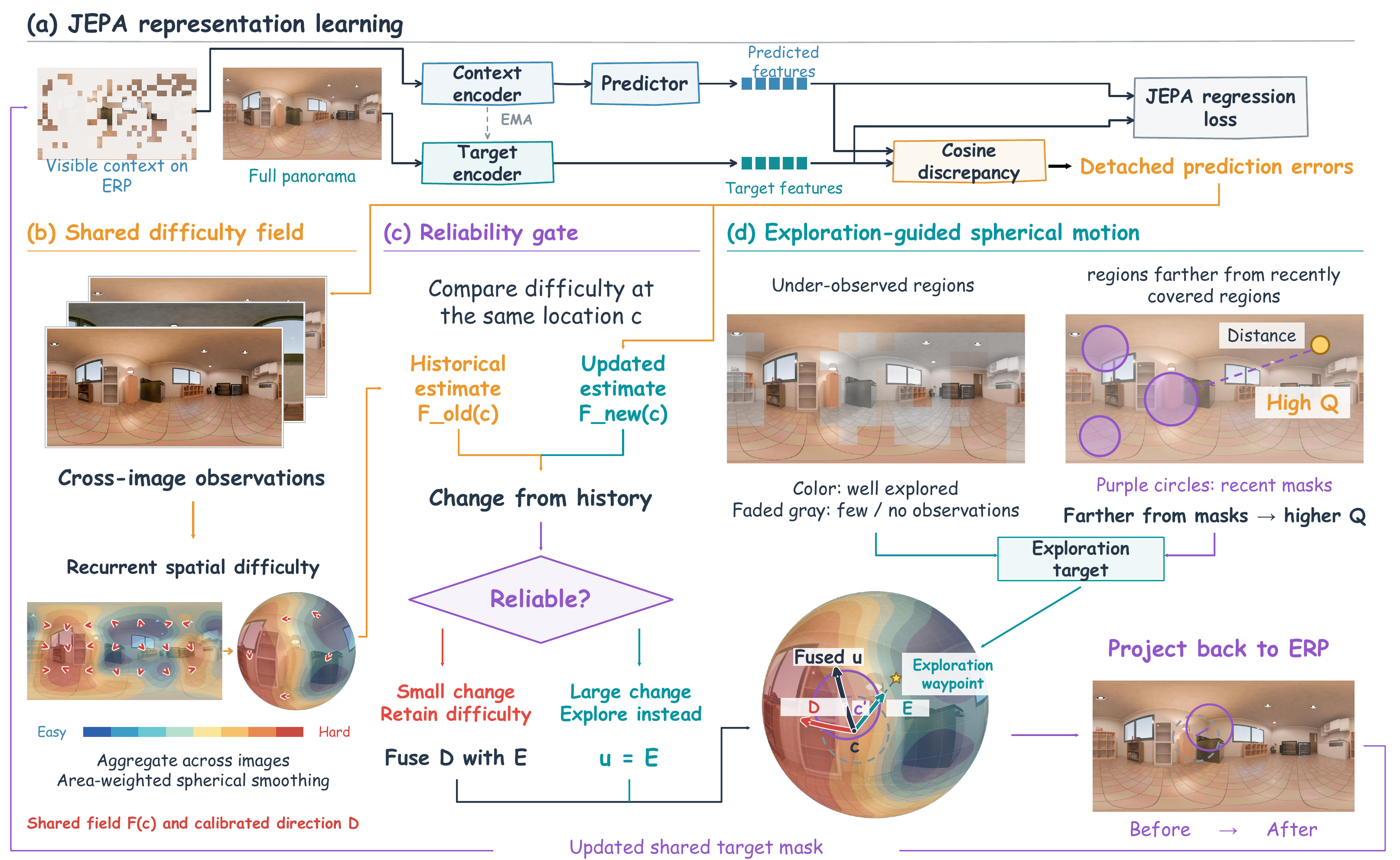}
  \caption{\textbf{SphereShift-JEPA: shared difficulty, reliability gate, and spherical mask motion.}
  (a) JEPA prediction--target discrepancies provide detached difficulty observations.
  (b) Image-wise memory accumulates errors at corresponding spherical locations across panoramas, forming a shared difficulty field.
  (c) The reliability gate compares the historical difficulty estimate \(F_{\mathrm{old}}(\mathbf c)\) with the updated estimate \(F_{\mathrm{new}}(\mathbf c)\) after incorporating the current observation. A large change indicates that the historical difficulty estimate is unreliable, activating the gate to suppress difficulty guidance and transfer its weight to exploration.
  (d) Exploration favors under-observed regions and locations beyond recent mask coverage. Its direction ($E$) combines with calibrated spherical difficulty guidance ($D$) to move masks from $\mathbf c$ to $\mathbf c'$.}
  \label{fig:method-overview}
\end{figure*}

SphereShift-JEPA improves the masking strategy of I-JEPA for panoramic vision. Figure~\ref{fig:method-overview} presents the training loop linking historical difficulty observations, reliability control, exploration, and spherical~mask~motion.

\subsection{Overview: Geometry-Consistent Prediction Targets and Adaptive Learning}
\label{sec:method_overview}

\paragraph{I-JEPA Prediction Mechanism.}
\looseness=-1
In I-JEPA~\cite{Assran_2023_CVPR}, masks divide an input image $X$ into visible context and target regions. The Context Encoder extracts context representations, while the Target Encoder provides target representations. Conditioned on context features and target positional embeddings, the Predictor estimates the target representations through latent-space prediction. In this process, the mask determines which image regions are selected as prediction targets. Its spatial shape and location distribution therefore directly affect the prediction tasks presented to the model during self-supervised learning~\cite{he2022masked,xie2022simmim,Assran_2023_CVPR}. Original I-JEPA employs random rectangular masks on the 2D image plane, which do not account for panoramic spherical geometry (see \hyperref[par:intro-mask-geometry]{Sec.~\ref*{sec:intro}} and Fig.~\ref{fig:intro-overview}a).

\paragraph{Spherical Mask Construction.}
\looseness=-1
To make prediction targets consistent with panoramic geometry, we define masks on the unit sphere $\mathbb S^2$ rather than on the 2D ERP plane. Specifically, for each panorama, we initialize $n$ circular spherical masks, whose centers are denoted by $\mathbf c_j\in\mathbb S^2$, where $j=1,\ldots,n$. Each mask has a fixed angular radius $\rho$, and its coverage is defined in terms of spherical geodesic distance.

For ERP patch $i$, we first map the longitude and latitude $(\lambda_i,\varphi_i)$ of its center to a direction on the unit sphere~\cite{Tan_2025_WACV}:
\begin{equation}
    \mathbf r_i = (\cos\varphi_i\cos\lambda_i,\;\cos\varphi_i\sin\lambda_i,\;\sin\varphi_i).
    \label{eq:erp_spherical_direction}
\end{equation}
\looseness=-1
Accordingly, the set of target patches associated with the $j$-th spherical mask is defined as:
\begin{equation}
    \mathcal M_j = \{\,i\mid\arccos(\mathbf c_j^{\top}\mathbf r_i)\leq\rho\,\}.
    \label{eq:spherical_mask}
\end{equation}
\looseness=-1
Here, $\arccos(\mathbf c_j^{\top}\mathbf r_i)$ denotes the spherical angular distance between patch $i$ and the mask center. Patches satisfying this condition are selected as target regions, thereby mapping the spherical mask back to the discrete ERP patch grid.

\looseness=-1
Unlike planar rectangles with a fixed pixel size, spherical masks with the same angular radius cover an identical area on the sphere and can naturally cross the horizontal ERP seam. We uniformly initialize the mask centers on the sphere and keep the angular radius of each mask fixed when constructing the target regions. We also constrain the total budget of the union of target patches, ensuring a consistent geometric scale and a comparable number of target patches across spatial locations (Fig.~\ref{fig:intro-overview}b).

\looseness=-1
After initialization, the spherical masks are iteratively updated during training, with each new position derived from the previous one. To determine the movement direction, we estimate local prediction difficulty from the discrepancy between predicted and target representations (Sec.~\ref{sec:prediction_difficulty}), and aggregate historical observations across images to construct a continuously updated spherical difficulty field that guides masks toward regions of increasing difficulty (Sec.~\ref{sec:spherical_difficulty}). We further introduce exploration (Sec.~\ref{sec:spherical_sampling}) and reliability control (Sec.~\ref{sec:reliable_guidance}). Taken together, these designs establish a panoramic masking strategy that respects spherical geometry while dynamically shifting target regions according to evolving prediction difficulty, balancing challenging prediction learning with sufficient spatial coverage throughout training.

\subsection{Computing Prediction Difficulty}
\label{sec:prediction_difficulty}

\paragraph{Difficulty Definition.}
\looseness=-1
For a target patch $i$, we measure latent prediction difficulty using the cosine distance between the predicted representation $\hat{\mathbf z}_i$ from the Predictor and the target representation $\mathbf z_i$ from the Target Encoder:
\begin{equation}
    d_i = 1-\frac{\hat{\mathbf z}_i^{\top}\mathbf z_i}
    {\|\hat{\mathbf z}_i\|_2\|\mathbf z_i\|_2}.
    \label{eq:patch_difficulty}
\end{equation}
\looseness=-1
A larger $d_i$ indicates greater difficulty in predicting the target representation at the corresponding location.

\subsection{Dynamic Spherical Difficulty Field }
\label{sec:spherical_difficulty}

\looseness=-1
As shown in Fig.~\ref{fig:intro-difficulty}, panoramic prediction difficulty exhibits shared spatial patterns that evolve during training (see \hyperref[par:intro-difficulty-analysis]{Sec.~\ref*{sec:intro}}). These observations motivate aggregating historical prediction errors across panoramas into a shared spherical difficulty field and updating it throughout training.

\paragraph{Cross-Image Historical Aggregation.}
\looseness=-1
For patch $i$ selected as a target in image $x$, let its prediction error be $d_{x,i}$. We aggregate valid observations collected at the same spatial location across different images and training steps to define the historical difficulty at that location as:
\begin{equation}
    \mu_i = \frac{\sum_{x\in\mathcal X_i}w_{x,i}d_{x,i}}{\sum_{x\in\mathcal X_i}w_{x,i}}
    \label{eq:historical_difficulty}
\end{equation}
\looseness=-1
Here, $\mathcal X_i$ denotes the set of all historical images with valid target observations at location $i$, and $w_{x,i}$ assigns larger weights to more recent observations and smaller weights to older ones, which allow the aggregated difficulty to better reflect the model's current learning state by emphasizing recent observations. Locations that have not been observed remain missing and are not treated as zero-error observations in the aggregation. To reduce the influence of differences in absolute prediction-error scales across spatial locations, we convert the aggregated difficulty values $\mu_i$ into relative difficulty ranks $R_i$ based on their ordering among observed~locations.

\paragraph{Continuous Spherical Modeling.}
\looseness=-1
Discrete patch-level difficulty estimates do not directly provide a continuous direction for spatial movement. We therefore organize neighborhoods on the unit sphere according to geodesic distance and smoothly aggregate the relative difficulties of neighboring locations. Let $\mathbf c$ denote the unit direction corresponding to the current mask center, and let $\mathbf r_i$ denote the spherical direction corresponding to the center of patch $i$. Their spherical distance and neighborhood weight are defined as:
\begin{equation}
    \theta_i(\mathbf c) = d_{\mathbb S^2}(\mathbf c,\mathbf r_i) = \arccos(\mathbf c^{\top}\mathbf r_i)
    \label{eq:spherical_distance}
\end{equation}
\begin{equation}
    K_{\sigma}(\mathbf c,\mathbf r_i) = \exp\!\left(-\frac{d_{\mathbb S^2}(\mathbf c,\mathbf r_i)^2}{2\sigma^2}\right)
    \label{eq:spherical_kernel}
\end{equation}
\looseness=-1
Based on this, we use the actual spherical area $a_i$ covered by each ERP patch at different latitudes as an area weight to construct a continuous spherical difficulty field:
\begin{equation}
    F(\mathbf c) = \frac{\sum_{i\in O}a_i K_{\sigma}(\mathbf c,\mathbf r_i)R_i}{\sum_{i\in O}a_i K_{\sigma}(\mathbf c,\mathbf r_i)}
    \label{eq:spherical_field}
\end{equation}
\looseness=-1
Here, $O$ denotes the set of locations with valid difficulty observations, and $\sigma$ controls the smoothing scale of the spherical neighborhood. Geodesic distance captures the true proximity relationship on the sphere, while area weighting accounts for the actual surface area represented by ERP sampling cells at different latitudes.

\paragraph{Local Difficulty Direction.}
\looseness=-1
At the current mask center $\mathbf c$, we compute the gradient of the spherical difficulty field and normalize this gradient to obtain the difficulty direction $\mathbf u_D(\mathbf c)$:
\begin{equation}
    \mathbf g(\mathbf c) = \nabla_{\mathbb S^2}F(\mathbf c),
    \qquad
    \mathbf u_D(\mathbf c) = \frac{\mathbf g(\mathbf c)}{\|\mathbf g(\mathbf c)\|_2}.
    \label{eq:difficulty_direction}
\end{equation}
\looseness=-1
This unit tangent vector points toward the steepest local increase in prediction difficulty and provides the difficulty guidance direction for subsequent mask movement.

\subsection{Exploration Field }
\label{sec:spherical_sampling}

\paragraph{Motivation for Exploration.}
\looseness=-1
Although the spherical difficulty field provides a direction of increasing prediction difficulty, relying on it alone is insufficient throughout training. In the early stages, many regions remain under-observed, making the estimated difficulty field incomplete and less reliable. In later stages, following difficulty guidance alone may cause masks to repeatedly concentrate in a limited set of challenging regions. We therefore introduce a spherical exploration field based on historical observation counts and distance to regions covered by recent masks.

\paragraph{Spherical Exploration Field.}
\looseness=-1
For each  patch center $\mathbf{p}$, let $\mathcal{C}(\mathbf{p})$ denote a collection of all patches covered
by a spherical mask centered at $\mathbf{p}$.
We compute a historical exploration score
$\overline{H}_t(\mathbf{p})$ and a recent coverage avoidance
score $\overline{Q}_t(\mathbf{p})$:
\begin{equation}
\begin{aligned}
\overline{H}_t(\mathbf{p})
&=
\frac{
\sum_{i\in\mathcal{C}(\mathbf{p})}
a_i\,\operatorname{Norm}_H
\!\left((1+n_i(t))^{-1}+\beta\tau_i(t)\right)
}{
\sum_{i\in\mathcal{C}(\mathbf{p})} a_i
},\\
\overline{Q}_t(\mathbf{p})
&=
\frac{
\sum_{i\in\mathcal{C}(\mathbf{p})}
a_i\,\operatorname{Norm}_Q
\!\left(d_{\mathbb{S}^2}(\mathbf{r}_i,\mathcal{R}_t)\right)
}{
\sum_{i\in\mathcal{C}(\mathbf{p})} a_i
}.
\end{aligned}
\label{eq:coverage_scores}
\end{equation}
\looseness=-1
Here, $n_i(t)$ is the normalized count of historical observation, $\tau_i(t)$ is the normalized time since the last
observation, and $\mathcal{R}_t$ is the union of recent mask
footprints.
The operators $\operatorname{Norm}_H$ and
$\operatorname{Norm}_Q$ apply fixed scaling and clipping
to $[0,1]$. The first score favors regions with few historical observations and long-unvisited
regions, while the second favors locations farther from
recently covered regions. Further details on the computation and normalization of the two scores are provided in Appendix~\ref{app:method_details}.
We combine them to obtain the exploration score:
\begin{equation}
E_t(\mathbf{p})
=
\lambda_t\overline{H}_t(\mathbf{p})
+
(1-\lambda_t)\overline{Q}_t(\mathbf{p}),
\label{eq:exploration_score}
\end{equation}
where $\lambda_t$ balances historical exploration and recent coverage avoidance.

\paragraph{Exploration Direction.}
\looseness=-1
We select the location $\mathbf p_t$ with the highest $E_t(\mathbf p)$, project the direction from the current mask center $\mathbf c$ toward $\mathbf p_t$ onto the tangent plane at $\mathbf c$, and normalize it to obtain the exploration direction:
\begin{equation}
    \mathbf u_E(\mathbf c) = \frac{\mathbf p_t-(\mathbf c^{\top}\mathbf p_t)\mathbf c}{\|\mathbf p_t-(\mathbf c^{\top}\mathbf p_t)\mathbf c\|_2}
    \label{eq:exploration_direction}
\end{equation}
\looseness=-1
The exploration direction $\mathbf{u}_E(\mathbf{c})$ encourages masks to visit under-observed and long-unvisited regions while encouraging separation from recent mask coverage. During early training, this helps expand spatial coverage and gradually establish a more complete spherical difficulty field. In later stages, it prevents masks from becoming trapped in locally challenging regions and repeatedly sampling the same areas, thereby maintaining continuous spatial exploration.
\subsection{Reliability Control and Final Mask Shifting}
\label{sec:reliable_guidance}

\paragraph{Reliability Gate.}
\looseness=-1
Having obtained the exploration direction $\mathbf{u}_E(\mathbf{c})$ and the difficulty direction $\mathbf{u}_D(\mathbf{c})$, we further assess the reliability of difficulty direction before combining the two directions. Since the historical difficulty field $F(\mathbf{c})$ aggregates observations across images, its estimates may differ from the difficulty indicated by the current observation. To prevent such discrepancies from destabilizing mask movement, we introduce a reliability gate that evaluates the change in the difficulty field at the current mask center. Specifically, we first obtain the historical difficulty estimate $F_{\mathrm{old}}(\mathbf c)$. After incorporating the latest prediction errors into the historical memory, we update the difficulty field following Sec.~\ref{sec:spherical_difficulty} and obtain $F_{\mathrm{new}}(\mathbf c)$. The difference between these two estimates measures how strongly the latest observation changes the historical difficulty estimate. When this change exceeds a predefined threshold, the reliability gate is activated, indicating that the current difficulty guidance is insufficiently supported. The gate then disables difficulty guidance for the current movement and transfers its weight entirely to exploration.

\paragraph{Direction Fusion.}
\looseness=-1
When the reliability gate is not activated, we combine the exploration direction $u_E(\mathbf c)$ and difficulty direction $u_D(\mathbf c)$ to obtain the final unit tangent direction:
\begin{equation}
    \mathbf u = \operatorname{Normalize}\!\left[w_E\mathbf u_E(\mathbf c)+w_D\mathbf u_D(\mathbf c)\right].
    \label{eq:direction_fusion}
\end{equation}
\looseness=-1
Here, $w_E$ and $w_D$ control the contributions of exploration and difficulty guidance, respectively. During early training, a higher exploration weight $w_E$ is used to expand spatial coverage and accumulate more difficulty observations. As training progresses, the difficulty weight $w_D$ gradually increases while maintaining a nonzero exploration contribution, allowing masks to increasingly focus on challenging regions without becoming trapped in localized areas.

When the reliability gate is activated, that means the difficulty guidance is temporarily unreliable. In this case, we set the difficulty weight to zero and transfer its entire contribution to exploration:
\begin{equation}
    w_E\leftarrow w_E+w_D,\qquad w_D\leftarrow 0.
    \label{eq:directional_consistency_gate}
\end{equation}
\looseness=-1
Through reliability control and stage-dependent weight adjustment, our method dynamically balances exploration and difficulty guidance, providing an appropriate movement direction for masks at different stages of training. The specific weight schedules and their numerical settings are provided in Appendix~\ref{app:method_details}.

\paragraph{Spherical Position Update.}
\looseness=-1
Given a unit tangent direction $\mathbf u$ and an angular step size $\eta$, we update the mask center using the spherical exponential map:
\begin{equation}
    \mathbf c' = \operatorname{Exp}_{\mathbf c}(\eta\mathbf u) = \cos\eta\,\mathbf c+\sin\eta\,\mathbf u
    \label{eq:spherical_motion}
\end{equation}
\looseness=-1
Here, $\mathbf c$ and $\mathbf c'$ denote the spherical center directions before and after a training step. After each update, the new spherical masks are projected back onto the ERP patch grid to define the prediction targets for the next training step. The complete pseudocode is provided in Appendix~\ref{app:training_pseudocode}.

\section{Experiments}
\label{sec:experiments}

\subsection{Experimental Setup}
\label{sec:experimental_setup}

\looseness=-1
We conduct experiments on PanoInfinigen~\cite{bozic2026pager} and Stanford2D3D~\cite{armeni2017stanford2d3d} to evaluate panoramic representation learning and cross-dataset generalization. PanoInfinigen is used for post-training and source-domain evaluation, while Stanford2D3D serves as the cross-dataset benchmark. We evaluate the learned representations on depth estimation and surface-normal estimation, together with spherical geometry evaluations focusing on seam consistency~\cite{shen2022panoformer} and high-latitude distortion under the ERP~\cite{ai2025survey,Coors_2018_ECCV,shen2022panoformer}. All downstream evaluations follow a consistent probing protocol to assess the quality of the learned representations~\cite{el2024probing}. Detailed experimental settings and evaluation protocols, including the treatment of external pretrained encoders, are provided in Appendix~\ref{app:evaluation_protocols}. Additional experimental results and qualitative visualizations are presented in Appendix~\ref{app:additional_experiments}.

\newcommand{\metricgain}[2]{\textcolor{green!45!black}{\ensuremath{#1}\,#2}}
\newcommand{\metricloss}[2]{\textcolor{red!80!black}{\ensuremath{#1}\,#2}}
\newcommand{\metriccell}[2]{\makebox[.155\columnwidth][r]{#1\hspace{1pt}\makebox[18pt][r]{\scriptsize #2}}}
\newcommand{\geomcell}[2]{\makebox[.29\columnwidth][r]{#1\hspace{2pt}\makebox[24pt][r]{\scriptsize #2}}}

\newcommand{\paperrowhighlight}[1]{\rlap{\color{yellow!65}\rule[-\dp\csname @arstrutbox\endcsname]{#1}{\dimexpr\ht\csname @arstrutbox\endcsname+\dp\csname @arstrutbox\endcsname\relax}}}

\subsection{Comparison with External Encoders}
\label{sec:external_encoders}

\looseness=-1
We compare SphereShift-JEPA with six pretrained visual encoders. DINOv2-B/14 and DINOv2-L/14~\cite{oquab2024dinov2} use discriminative self-supervised learning; DSeq-JEPA-H/14~\cite{he2026dseqjepa} and DMT-JEPA~\cite{mo2024dmtjepa} use latent feature prediction; CAPI-L/14~\cite{darcet2025capi} uses clustering-based masked prediction. Original I-JEPA~\cite{Assran_2023_CVPR} serves as the primary reference. All models undergo panoramic post-training on the same 20,000 PanoInfinigen images for six epochs, with model-specific optimization settings where necessary. We evaluate their representations before and after post-training using a unified frozen-encoder probing protocol with identical downstream data splits and evaluation metrics.

\begin{table*}[!t]
    \centering
    \setlength{\aboverulesep}{1pt}
    \setlength{\belowrulesep}{1pt}
    \footnotesize
    \setlength{\tabcolsep}{3pt}
    \renewcommand{\arraystretch}{1.00}
    \newcommand{\pairscore}[3]{\mbox{#1\,/\,#2\enspace #3}}
    \caption{Comparison with external encoders on PanoInfinigen. Each cell lists Pre/Post scores followed by the absolute change. Pre/Post denote before/after panoramic post-training; green/red indicates improvement/degradation. Changes in $\delta_1$ are in percentage points. Normal error is the mean angular error in degrees.}
    \label{tab:external_encoders}
    \begin{tabular*}{\textwidth}{@{\extracolsep{\fill}}lcccc@{}}
        \toprule
        & \multicolumn{3}{c}{Depth} & Normal \\
        \cmidrule(lr){2-4}\cmidrule(l){5-5}
        Encoder & Abs Rel$\downarrow$ & RMSE (m)$\downarrow$ & $\delta_1$ (\%)$\uparrow$ & MAE ($^{\circ}$)$\downarrow$ \\
        \midrule
        DINOv2-B/14 & \pairscore{0.390}{0.414}{\metricloss{\uparrow}{0.024}} & \pairscore{0.474}{0.492}{\metricloss{\uparrow}{0.018}} & \pairscore{66.74}{60.59}{\metricloss{\downarrow}{6.15}} & \pairscore{16.42}{19.08}{\metricloss{\uparrow}{2.66}} \\
        DINOv2-L/14 & \pairscore{0.353}{0.348}{\metricgain{\downarrow}{0.005}} & \pairscore{0.421}{0.441}{\metricloss{\uparrow}{0.020}} & \pairscore{67.53}{64.37}{\metricloss{\downarrow}{3.16}} & \pairscore{16.57}{17.20}{\metricloss{\uparrow}{0.63}} \\
        DSeq-JEPA-H/14 & \pairscore{0.363}{0.305}{\metricgain{\downarrow}{0.058}} & \pairscore{0.493}{0.417}{\metricgain{\downarrow}{0.076}} & \pairscore{57.69}{66.97}{\metricgain{\uparrow}{9.28}} & \pairscore{20.75}{17.05}{\metricgain{\downarrow}{3.70}} \\
        CAPI-L/14 & \pairscore{0.330}{0.307}{\metricgain{\downarrow}{0.023}} & \pairscore{0.398}{0.372}{\metricgain{\downarrow}{0.026}} & \pairscore{68.71}{72.07}{\metricgain{\uparrow}{3.36}} & \pairscore{16.80}{15.37}{\metricgain{\downarrow}{1.43}} \\
        DMT-JEPA & \pairscore{0.405}{0.322}{\metricgain{\downarrow}{0.083}} & \pairscore{0.515}{0.472}{\metricgain{\downarrow}{0.042}} & \pairscore{57.38}{58.72}{\metricgain{\uparrow}{1.34}} & \pairscore{20.93}{19.70}{\metricgain{\downarrow}{1.23}} \\
        I-JEPA-H/14 & \pairscore{0.405}{0.354}{\metricgain{\downarrow}{0.051}} & \pairscore{0.515}{0.486}{\metricgain{\downarrow}{0.028}} & \pairscore{57.38}{58.89}{\metricgain{\uparrow}{1.51}} & \pairscore{20.93}{21.84}{\metricloss{\uparrow}{0.91}} \\
        \midrule
        \paperrowhighlight{\textwidth}\textbf{Ours (SS-JEPA)} & \pairscore{0.405}{\textbf{0.278}}{\metricgain{\boldsymbol{\downarrow}}{\textbf{0.128}}} & \pairscore{0.515}{\textbf{0.364}}{\metricgain{\boldsymbol{\downarrow}}{\textbf{0.151}}} & \pairscore{57.38}{\textbf{73.57}}{\metricgain{\boldsymbol{\uparrow}}{\textbf{16.19}}} & \pairscore{20.93}{\textbf{14.77}}{\metricgain{\boldsymbol{\downarrow}}{\textbf{6.16}}} \\
        \bottomrule
    \end{tabular*}
\end{table*}

\looseness=-1
As shown in Table~\ref{tab:external_encoders}, the original I-JEPA representation does not consistently match the strongest external encoders before panorama post-training. However, under the same post-training data budget, our proposed method achieves the largest overall performance gains and the strongest final performance among the compared approaches.

\subsection{Spherical Geometric Evaluation}
\label{sec:spherical_geometric_evaluation}

\looseness=-1
To evaluate whether learned representations capture the geometric properties of panoramic images, we conduct spherical geometric evaluations focusing on seam continuity and robustness to high-latitude distortion. These metrics characterize two fundamental aspects of ERP geometry: spatial continuity across the horizontal wrap-around boundary~\cite{albanis2021pano3d,shen2022panoformer} and robustness to the latitude-dependent distortions introduced by the projection~\cite{ai2025survey,Coors_2018_ECCV,shen2022panoformer}.

\begin{table*}[!t]
    \centering
    \setlength{\aboverulesep}{1pt}
    \setlength{\belowrulesep}{1pt}
    \footnotesize
    \setlength{\tabcolsep}{3pt}
    \renewcommand{\arraystretch}{1.00}
    \newcommand{\pairscore}[3]{\mbox{#1\,/\,#2\enspace #3}}
    \caption{Spherical geometric evaluation on PanoInfinigen. Cells list Pre/Post scores followed by absolute changes; Pre/Post correspond to N0/N20k6 (20,000 images, 6 epochs). We evaluate ERP latitude bands of $60$--$90^{\circ}$ (high-latitude) and $75$--$90^{\circ}$ (polar). LRCE evaluates depth seam continuity. All metrics are lower-is-better; arrows show absolute changes from Pre to Post (green: improvement; red: degradation).}
    \label{tab:spherical_geometry}
    \begin{tabular*}{\textwidth}{@{\extracolsep{\fill}}lccccc@{}}
        \toprule
        & \multicolumn{3}{c}{Depth} & \multicolumn{2}{c}{Surface normals} \\
        \cmidrule(lr){2-4}\cmidrule(l){5-6}
        Encoder & \shortstack{Seam LRCE\\(m)$\downarrow$} & \shortstack{High-lat. RMSE\\(m)$\downarrow$} & \shortstack{Polar RMSE\\(m)$\downarrow$} & \shortstack{High-lat. MAE\\($^{\circ}$)$\downarrow$} & \shortstack{Polar MAE\\($^{\circ}$)$\downarrow$} \\
        \midrule
        DINOv2-B/14 & \pairscore{0.249}{0.253}{\metricloss{\uparrow}{0.004}} & \pairscore{0.271}{0.306}{\metricloss{\uparrow}{0.034}} & \pairscore{0.277}{0.292}{\metricloss{\uparrow}{0.014}} & \pairscore{9.61}{11.46}{\metricloss{\uparrow}{1.85}} & \pairscore{7.99}{8.45}{\metricloss{\uparrow}{0.46}} \\
        DINOv2-L/14 & \pairscore{0.246}{0.229}{\metricgain{\downarrow}{0.017}} & \pairscore{0.368}{0.360}{\metricgain{\downarrow}{0.008}} & \pairscore{0.288}{0.276}{\metricgain{\downarrow}{0.012}} & \pairscore{9.43}{9.87}{\metricloss{\uparrow}{0.44}} & \pairscore{7.69}{7.55}{\metricgain{\downarrow}{0.14}} \\
        DSeq-JEPA-H/14 & \pairscore{0.238}{0.201}{\metricgain{\downarrow}{0.036}} & \pairscore{0.344}{0.309}{\metricgain{\downarrow}{0.035}} & \pairscore{0.320}{0.287}{\metricgain{\downarrow}{0.033}} & \pairscore{14.24}{11.11}{\metricgain{\downarrow}{3.13}} & \pairscore{11.43}{9.07}{\metricgain{\downarrow}{2.36}} \\
        CAPI-L/14 & \pairscore{0.224}{0.200}{\metricgain{\downarrow}{0.024}} & \pairscore{0.342}{0.314}{\metricgain{\downarrow}{0.028}} & \pairscore{0.314}{0.300}{\metricgain{\downarrow}{0.015}} & \pairscore{11.83}{10.03}{\metricgain{\downarrow}{1.80}} & \pairscore{8.26}{7.78}{\metricgain{\downarrow}{0.48}} \\
        DMT-JEPA & \pairscore{0.247}{0.182}{\metricgain{\downarrow}{0.065}} & \pairscore{0.369}{0.329}{\metricgain{\downarrow}{0.040}} & \pairscore{0.358}{0.326}{\metricgain{\downarrow}{0.032}} & \pairscore{14.40}{13.41}{\metricgain{\downarrow}{0.99}} & \pairscore{12.28}{11.76}{\metricgain{\downarrow}{0.52}} \\
        I-JEPA-H/14 & \pairscore{0.247}{0.236}{\metricgain{\downarrow}{0.011}} & \pairscore{0.369}{0.386}{\metricloss{\uparrow}{0.017}} & \pairscore{0.358}{0.354}{\metricgain{\downarrow}{0.004}} & \pairscore{14.40}{15.65}{\metricloss{\uparrow}{1.25}} & \pairscore{12.28}{12.45}{\metricloss{\uparrow}{0.17}} \\
        \midrule
        \paperrowhighlight{\textwidth}\textbf{Ours (SS-JEPA)} & \pairscore{0.247}{\textbf{0.172}}{\metricgain{\boldsymbol{\downarrow}}{\textbf{0.075}}} & \pairscore{0.369}{\textbf{0.307}}{\metricgain{\boldsymbol{\downarrow}}{\textbf{0.062}}} & \pairscore{0.358}{\textbf{0.260}}{\metricgain{\boldsymbol{\downarrow}}{\textbf{0.097}}} & \pairscore{14.40}{\textbf{9.28}}{\metricgain{\boldsymbol{\downarrow}}{\textbf{5.12}}} & \pairscore{12.28}{\textbf{6.95}}{\metricgain{\boldsymbol{\downarrow}}{\textbf{5.33}}} \\
        \bottomrule
    \end{tabular*}
\end{table*}

\looseness=-1
As shown in Table~\ref{tab:spherical_geometry}, all compared encoders exhibit noticeable limitations in spherical geometric understanding, highlighting the challenges of adapting generic visual representations to panoramic geometry. Under the same post-training budget, our method achieves the largest improvements across all five geometric metrics and obtains the best final performance. These results demonstrate the effectiveness of combining spherical geometry-aware target construction with difficulty-guided mask shifting for improving panoramic geometric representations.

\subsection{Ablation Study}
\label{sec:ablation_studies}

\begin{figure*}[!tp]
    \centering
    \includegraphics[width=.96\textwidth,trim=0 4pt 0 0,clip]{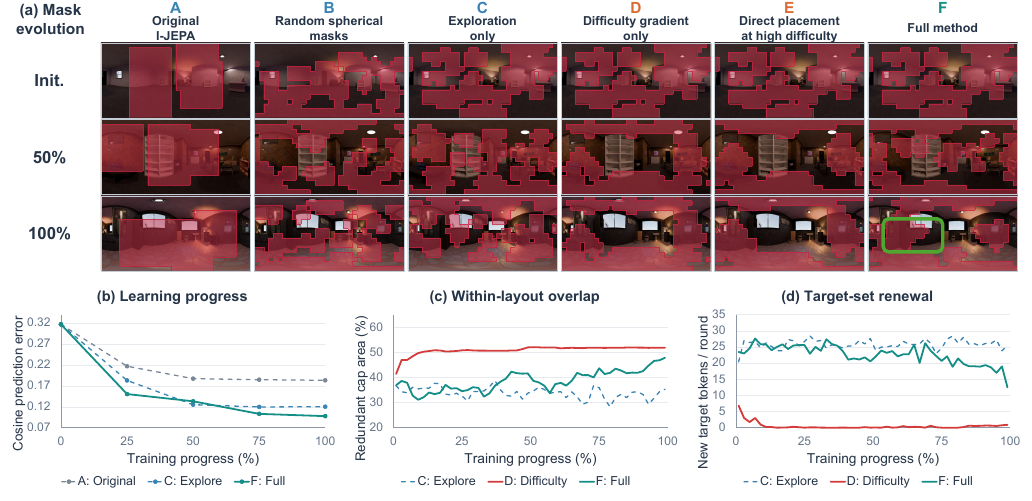}
    \caption{\textbf{Difficulty-guided focusing with sustained target renewal.}
    (a) Mask evolution at initialization, 50\%, and 100\% of training; red denotes targets and the green box highlights a selected region. Each row shares one panorama.
    (b) Prediction-target error on a selected panorama: Full improves more than exploration during the second half of training and achieves lower late-stage error.
    (c,d) Difficulty-only sampling accumulates overlapping masks and stalls, whereas Full becomes more concentrated than exploration while sustaining target renewal.
    A--F follow Table~\ref{tab:ablation_studies}, with F denoting Full. }
    \label{fig:ablation_mask_distributions}
    \label{fig:ablation_qualitative}
\end{figure*}

\looseness=-1
We conduct a series of ablation experiments to investigate the contributions of the key components in our proposed framework, including spherical masking, exploration-aware target selection, and difficulty-guided movement. We compare six configurations under identical training settings, with quantitative results reported in Table~\ref{tab:ablation_studies}. Figure~\ref{fig:ablation_qualitative} complements these results with target-mask evolution (a), learning progress on a selected panorama (b), and quantitative sampling dynamics (c,d).

\begin{table}[!htbp]
    \centering
    \setlength{\aboverulesep}{1pt}
    \setlength{\belowrulesep}{1pt}
    \footnotesize
    \setlength{\tabcolsep}{1.5pt}
    \setlength{\fboxsep}{1.2pt}
    \renewcommand{\arraystretch}{1.00}
    \caption{Ablation studies under identical training settings. A--F denote the six configurations; F is the full method. Depth is evaluated using Abs Rel, RMSE, and $\delta_1$; $\delta_1$ is reported as a percentage, and normal error is the mean angular error in degrees.}
    \label{tab:ablation_studies}
    \begin{tabular*}{\columnwidth}{@{\extracolsep{\fill}}llcccc@{}}
        \toprule
        & & \multicolumn{3}{c}{Depth} & Normal \\
        \cmidrule(lr){3-5}\cmidrule(l){6-6}
        ID & Configuration & Abs Rel$\downarrow$ & RMSE$\downarrow$ & $\delta_1$ (\%)$\uparrow$ & MAE$\downarrow$ \\
        \midrule
        A & Original I-JEPA & 0.3541 & 0.4864 & 58.89 & 21.84 \\
        B & Random spherical & 0.3389 & 0.4284 & 66.39 & 18.33 \\
        C & Exploration only & 0.2948 & 0.3936 & 70.88 & 16.52 \\
        D & Difficulty only & 0.3404 & 0.5573 & 61.85 & 19.14 \\
        E & Static hard placement & 0.3823 & 0.5842 & 60.50 & 20.44 \\

        \midrule
        \paperrowhighlight{\columnwidth}\textbf{F} & \textbf{Full method} & \textbf{0.2776} & \textbf{0.3637} & \textbf{73.57} & \textbf{14.77} \\
        \bottomrule
    \end{tabular*}
\end{table}

\paragraph{Effect of Spherical Mask Construction.}
\looseness=-1
We first investigate the contribution of spherical mask construction by comparing the original I-JEPA (A) with randomly initialized spherical masks (B). As shown in the seam evaluation, spherical masking reduces the depth seam error from 0.2360 to 0.1909 and the surface normal seam error from 15.43$^{\circ}$ to 12.27$^{\circ}$, corresponding to reductions of 19.1\% and 20.5\%, respectively. These improvements indicate that constructing prediction targets directly on the sphere naturally facilitates learning geometric continuity across the ERP seam. Furthermore, as reported in Table~\ref{tab:ablation_studies}, variant B also achieves better depth estimation and surface normal prediction than the original I-JEPA. This demonstrates that spherical mask construction improves not only seam-specific geometric consistency but also the quality of panoramic geometric representations.

\paragraph{Static High-Difficulty Mask Placement.}
\looseness=-1
We introduce variant E to investigate whether directly targeting initially difficult regions is sufficient for effective panoramic representation learning. After a brief warm-up stage to estimate the initial difficulty field, we place masks at the most challenging regions and keep their positions fixed throughout the remaining training process. As shown in Table~\ref{tab:ablation_studies}, this variant exhibits degraded performance compared with the original I-JEPA, suggesting that concentrating prediction targets on initially difficult regions does not necessarily facilitate effective learning. Furthermore, as illustrated in Fig.~\ref{fig:ablation_qualitative}, the mask positions of the full method increasingly diverge from those of variant E during the middle and later stages of training. This observation reflects the evolving nature of prediction difficulty and highlights the need to continuously update mask positions according to the changing difficulty distribution, rather than relying on initially identified difficult regions.

\paragraph{Complementary Effects of Exploration and Difficulty Guidance.}
\looseness=-1
We compare exploration-only sampling (C) and difficulty-only mask shifting (D) to investigate the complementary roles of the two mechanisms. As shown in Fig.~\ref{fig:ablation_qualitative}(b), exploration-only sampling achieves rapid error reduction during early training, but its learning progress slows in the middle and later stages. In contrast, the full method continues to improve as difficulty guidance receives increasing weight. This difference is also reflected in polar geometric evaluation: the exploration-only variant achieves a polar depth RMSE of 0.4895, whereas the full method reduces it to 0.260, corresponding to a 46.9\% reduction. This result highlights the importance of difficulty guidance in directing learning toward challenging spherical regions that may otherwise receive insufficient attention through exploration alone.

\looseness=-1
Conversely, difficulty-only shifting suffers from insufficient spatial exploration. As shown in Fig.~\ref{fig:ablation_qualitative}(a), the mask distribution of variant D increasingly resembles that of the static high-difficulty placement variant E, with masks concentrating in a limited set of challenging regions. Once masks reach these regions, the difficulty gradient may provide insufficient guidance for further movement. This behavior is further supported by the high spherical cap overlap and nearly zero target-set renewal in Fig.~\ref{fig:ablation_qualitative}(c) and Fig.~\ref{fig:ablation_qualitative}(d), respectively. Without exploration, masks repeatedly revisit similar regions and fail to discover new prediction targets. In contrast, the full method maintains broader spatial coverage while continuing to follow evolving difficulty patterns. These results demonstrate that exploration helps establish and update the spatial difficulty field while preventing localized sampling concentration, whereas difficulty guidance directs learning toward challenging regions. Their combination enables more effective and balanced panoramic representation learning.

\subsection{Cross-Dataset Generalization}
\label{sec:data_efficiency_generalization}

\begin{table}[!t]
    \centering
    \setlength{\aboverulesep}{1pt}
    \setlength{\belowrulesep}{1pt}
    \footnotesize
    \setlength{\tabcolsep}{4pt}
    \renewcommand{\arraystretch}{1.00}
    \caption{Cross-dataset evaluation on Stanford2D3D after panoramic post-training on 20,000 PanoInfinigen images for 6 epochs. High-latitude and polar evaluations use the $60$--$90^{\circ}$ and $75$--$90^{\circ}$ latitude ranges, respectively. The two normal seam errors are corrected using ground truth (GT). All nine metrics are lower-is-better.}
    \label{tab:stanford_cross_dataset}
    \begin{tabular*}{\columnwidth}{@{\extracolsep{\fill}}lc>{\columncolor{yellow!65}[4pt][0pt]}c@{}}
        \toprule
        Metric $\downarrow$ & I-JEPA & \multicolumn{1}{c@{}}{\textbf{Ours}} \\
        \midrule
        Depth RMSE (m) & 1.15392 & \textbf{1.09026} \\
        High-latitude RMSE (m) & 1.01328 & \textbf{0.77309} \\
        Polar RMSE (m) & 1.08501 & \textbf{0.79408} \\
        Depth seam LRCE (m) & 0.34779 & \textbf{0.30259} \\
        \midrule
        Normal MAE ($^{\circ}$) & 30.235 & \textbf{25.376} \\
        High-latitude MAE ($^{\circ}$) & 20.786 & \textbf{15.231} \\
        Polar MAE ($^{\circ}$) & 16.862 & \textbf{12.191} \\
        GT-corrected seam angle ($^{\circ}$) & 17.576 & \textbf{13.218} \\
        GT-corrected seam vector $L_2$ & 0.41991 & \textbf{0.32336} \\
        \bottomrule
    \end{tabular*}
\end{table}

\looseness=-1
To evaluate the transferability of the learned representations, we conduct cross-dataset evaluation on Stanford2D3D using the depth and surface normal probes trained on PanoInfinigen. The trained probes are directly transferred to Stanford2D3D without retraining or fine-tuning on the target dataset. As shown in Table~\ref{tab:stanford_cross_dataset}, our method consistently outperforms the original I-JEPA across all nine evaluation metrics, covering depth estimation, surface normal prediction, and spherical geometric consistency. Notably, the improvements are particularly pronounced in high-latitude and polar regions, where depth RMSE decreases by 23.7\% and 26.8\%, respectively, while surface normal MAE decreases by 26.7\% and 27.7\%, respectively. Our method also achieves lower errors in seam continuity evaluations, demonstrating improved geometric consistency across the ERP boundary. These results indicate that the benefits of spherical mask dynamics extend beyond the source training distribution, improving the transferability of panoramic geometric representations to previously unseen scenes.

\section{Conclusion}
\label{sec:conclusion}

\looseness=-1
In this work, we introduce SphereShift-JEPA, a spherical mask shifting framework for panoramic representation learning. We find that panoramic prediction difficulty exhibits strong spatial dependence and consistent patterns across different images, while evolving throughout training. By aggregating historical prediction errors, we construct a continuously updated spherical difficulty field to guide mask shifting. Together with spatial exploration and reliability control, this enables more effective target selection throughout training. Extensive experiments demonstrate improvements in panoramic depth estimation, surface normal prediction, spherical geometric consistency, and cross-dataset generalization. Our work suggests that representation learning in specialized visual domains can benefit from organizing self-supervised prediction tasks according to the underlying geometric structure and spatial distribution of prediction difficulty. This offers a promising direction for extending general-purpose pretrained representations to specialized visual domains without redesigning the underlying architectures.

{\small
\fontsize{8.8}{10.3}\selectfont
\renewcommand{\bibsection}{\section*{\refname}\phantomsection\addcontentsline{toc}{section}{\refname}}
\bibliographystyle{ieeenat_fullname}
\bibliography{main}
}

\clearpage
\addtocontents{toc}{\protect\setcounter{tocdepth}{2}}
\appendixcontents
\twocolumn
\appendix
\setlength{\textfloatsep}{6pt plus 1pt minus 1pt}
\setlength{\dbltextfloatsep}{6pt plus 1pt minus 1pt}
\setlength{\floatsep}{4pt plus 1pt minus 1pt}
\setlength{\dblfloatsep}{4pt plus 1pt minus 1pt}
\setlength{\intextsep}{6pt plus 1pt minus 1pt}
\setlength{\abovecaptionskip}{3pt}
\setlength{\belowcaptionskip}{0pt}

\renewcommand{\paragraph}[1]{\par\vspace{.2em}\noindent\phantomsection\addcontentsline{toc}{paragraph}{#1}\textbf{#1}\hspace{.5em}}

  \setlength{\abovedisplayskip}{3pt plus 1pt minus 1pt}%
  \setlength{\belowdisplayskip}{3pt plus 1pt minus 1pt}%
  \setlength{\abovedisplayshortskip}{2pt plus 1pt}%
  \setlength{\belowdisplayshortskip}{3pt plus 1pt minus 1pt}%
\raggedbottom

\section{Method Details}
\label{app:method_details}

\subsection{Detailed Computation of the Spherical Exploration Field}
\label{app:method_implementation}
\label{app:exploration_field_details}

The spherical exploration field combines historical observation coverage and spatial distance from recently covered regions. Let $\mathbf r_i$ and $a_i$ denote the spherical center and area of ERP patch $i$. For a candidate mask center $\mathbf p$, let $\mathcal C(\mathbf p)$ denote the patches covered by its spherical mask:
\begin{equation}
    \mathcal C(\mathbf p)=
    \left\{i:\arccos(\mathbf p^{\top}\mathbf r_i)<\rho\right\},
    \label{eq:app_candidate_coverage}
\end{equation}
where $\rho$ is the prescribed angular radius defined in Sec.~3.1.

\subsubsection{Historical Exploration Score}
\label{app:historical_exploration_score}

Let $N_i(t)$ denote the number of training images with valid historical target observations at patch $i$ up to batch $t$. Repeated observations within the same image update the existing record without increasing the count. We normalize the count using the effective batch size $B_{\mathrm{img}}=8$:
\begin{equation}
    n_i(t)=\frac{N_i(t)}{B_{\mathrm{img}}}.
    \label{eq:app_observation_count}
\end{equation}

Let $\ell_i(t)$ denote the batch index of the most recent valid observation at location $i$, initialized to $-1$ for unobserved locations. With mask update interval $P_m=3$ and total training batches $T$, the normalized observation age is
\begin{equation}
    \tau_i(t)=
    \frac{\bigl[\lfloor t/P_m\rfloor-\lfloor\ell_i(t)/P_m\rfloor\bigr]_+}{T/P_m},
    \quad [x]_+=\max(x,0).
    \label{eq:app_observation_recency}
\end{equation}

The historical exploration score at each patch is
\[
    h_i(t)=\operatorname{clip}_{[0,1]}\!\left(
    \frac{1}{1.25}\left[\frac{1}{1+n_i(t)}+0.25\tau_i(t)\right]\right),
\]
and its spherical area-weighted average over a candidate mask region is
\begin{equation}
    \overline H_t(\mathbf p)=
    \frac{\sum_{i\in\mathcal C(\mathbf p)}a_i h_i(t)}
         {\sum_{i\in\mathcal C(\mathbf p)}a_i}.
    \label{eq:app_regional_historical_score}
\end{equation}

\subsubsection{Recent Coverage Avoidance Score}
\label{app:recent_coverage_avoidance_score}

We retain the latest $L=4$ complete mask layouts before movement, including the current layout. Let $\mathcal W_t$ index all masks in these layouts. The shortest spherical distance from patch center $\mathbf r_i$ to their union of covered regions is
\begin{equation}
    d_i(t)=\min_{(s,j)\in\mathcal W_t}
    \left[\arccos\!\left(\mathbf r_i^{\top}\mathbf c_j^{(s)}\right)-\alpha_j\right]_+,
    \label{eq:app_recent_coverage_distance}
\end{equation}
where $\mathbf c_j^{(s)}$ and $\alpha_j$ denote the center and angular radius of the corresponding historical mask. This measures the geodesic distance to the coverage boundary and is zero inside recently covered regions.

The patch-level avoidance score and its area-weighted average are
\begin{equation}
    \begin{aligned}
        q_i(t)&=\operatorname{clip}_{[0,1]}\!\left(\frac{d_i(t)}{\rho_Q}\right),\\
        \overline Q_t(\mathbf p)&=
        \frac{\sum_{i\in\mathcal C(\mathbf p)}a_i q_i(t)}
             {\sum_{i\in\mathcal C(\mathbf p)}a_i}.
    \end{aligned}
    \label{eq:app_regional_recent_coverage_score}
\end{equation}

We set $\rho_Q$ to the angular radius of a spherical cap whose area equals that of 12 average ERP patches:
\begin{equation}
    2\pi(1-\cos\rho_Q)=12\frac{4\pi}{512},
    \qquad \rho_Q\approx17.61^\circ.
    \label{eq:app_recent_coverage_threshold}
\end{equation}

Historical observations are updated at every training batch, whereas recent layout history is updated at each mask movement step.

\subsection{Stage-dependent Weight Scheduling and Reliability Gating}
\label{app:method_hyperparameters}
\label{app:weight_scheduling_reliability}

The exploration and difficulty weights $w_E$ and $w_D$ control the fusion of the two movement directions, while $\lambda_t$ balances historical exploration and recent coverage avoidance within the exploration field. These weights operate at different levels.

\subsubsection{Stage-dependent Weight Scheduling}
\label{app:stage_dependent_weight_scheduling}

Let $T$ denote the total number of effective training batches and $P_m=3$ the mask movement interval. We define $K=T/P_m$. After completing $b$ effective batches, the zero-based movement index is
\begin{equation}
    k=\frac{b}{P_m}-1,\qquad k=0,\ldots,K-2.
    \label{eq:app_control_index}
\end{equation}

The scheduling progress and nominal weights are
\begin{equation}
    s_k=\operatorname{clip}_{[0,1]}\!\left(\frac{k-20}{K-22}\right),
    \label{eq:app_scheduling_progress}
\end{equation}
\begin{equation}
    \bar w_E(k)=0.90-0.55s_k,\qquad \bar w_D(k)=0.10+0.55s_k.
    \label{eq:app_nominal_exploration_weight}
\end{equation}

Thus, the nominal weights transition from $(0.90,0.10)$ to $(0.35,0.65)$, retaining a nonzero exploration contribution throughout training. For the main $20\mathrm{K}\times6$ setting, $T=15{,}000$ and $K=5{,}000$; the linear schedule starts at the control after batch 63 and reaches its endpoint after batch 14,997.

\subsubsection{Observation-aware Confidence and Reliability Gating}
\label{app:reliability_gated_weight_adjustment}
\label{app:observation_aware_confidence}

As described in Sec.~3.5, the reliability gate evaluates changes in historical difficulty estimates after incorporating new observations. Confidence is primarily determined by this change and calibrated by effective evidence, estimation stability, and observation freshness. It is computed before relative-rank conversion and spherical smoothing:
\begin{equation}
    \begin{aligned}
        \gamma_i(t)={}&\frac{N_i^{\mathrm{eff}}}{N_i^{\mathrm{eff}}+16}
        \cdot\frac{1}{1+s_i/0.1}\cdot 2^{-\Delta t_i/60}\\
        &{}\cdot\frac{1}{1+|\mu_i^{\mathrm{fast}}-\mu_i^{\mathrm{pub}}|/0.1}.
    \end{aligned}
    \label{eq:app_patch_observation_confidence}
\end{equation}

The effective observation count and estimation uncertainty are
\begin{equation}
    N_i^{\mathrm{eff}}=\frac{\bigl(\sum_x w_{x,i}\bigr)^2}{\sum_x w_{x,i}^2},
    \qquad s_i=\sqrt{\frac{V_i}{\max(1,N_i^{\mathrm{eff}})}}.
    \label{eq:app_effective_observation_count}
\end{equation}
Here, $w_{x,i}$ denotes the observation weight, $V_i$ the weighted variance, and $\Delta t_i$ the number of effective batches since the latest valid observation. $\mu_i^{\mathrm{pub}}$ denotes the historical difficulty estimate, while $\mu_i^{\mathrm{fast}}$ denotes the updated difficulty estimate after incorporating the latest observations.

The confidence at mask center $\mathbf c$ is obtained through spherical area-weighted kernel aggregation:
\begin{equation}
    \kappa(\mathbf c)=
    \frac{\sum_{i\in\mathcal I}a_iK_\sigma(\mathbf c,\mathbf r_i)\gamma_i(t)}
         {\sum_{i\in\mathcal I}a_iK_\sigma(\mathbf c,\mathbf r_i)}.
    \label{eq:app_spherical_observation_confidence}
\end{equation}

Unobserved locations receive zero confidence and remain in the aggregation denominator. The reliability gate is activated when
\begin{equation}
    \kappa(\mathbf c)<0.55\quad\text{or}\quad \|\mathbf g(\mathbf c)\|_2<10^{-10}.
    \label{eq:app_reliability_gate_activation}
\end{equation}

When activated, the nominal difficulty weight is transferred entirely to exploration:
\begin{equation}
    w_E=\bar w_E+\bar w_D=1,\qquad w_D=0.
    \label{eq:app_gated_direction_weights}
\end{equation}

Otherwise, the nominal stage-dependent weights are retained. The first shared difficulty field is published after 60 effective batches.

\subsubsection{Mixing Weights within the Exploration Field}
\label{app:exploration_mixing_weights}

The nominal weights for the two exploration components are
\begin{equation}
    \bar w_H(k)=0.60-0.45s_k,\qquad \bar w_Q(k)=0.30-0.10s_k.
    \label{eq:app_nominal_exploration_components}
\end{equation}

Accounting for the reliability gate, the exploration mixing coefficient for mask $j$ is
\begin{equation}
    \lambda_{k,j}=
    \begin{cases}
        \dfrac{\bar w_H(k)}{\bar w_H(k)+\bar w_Q(k)}, & \text{gate inactive},\\[8pt]
        \dfrac{\bar w_H(k)+\bar w_D(k)}{\bar w_H(k)+\bar w_Q(k)+\bar w_D(k)}, & \text{gate active}.
    \end{cases}
    \label{eq:app_exploration_mixing_by_gate}
\end{equation}

Equivalently, the two cases give
\begin{equation}
    \lambda_{k,j}=
    \begin{cases}
        \dfrac{0.60-0.45s_k}{0.90-0.55s_k}, & \text{gate inactive},\\[8pt]
        0.70+0.10s_k, & \text{gate active}.
    \end{cases}
    \label{eq:app_exploration_mixing_by_schedule}
\end{equation}

Since reliability gating is performed independently for each mask, different masks may have different mixing coefficients at the same training step. These adjustments only control the relative contributions within the exploration field and the final movement direction.

\section{Algorithmic Details}
\label{app:training_pseudocode}

\subsection{Overall Training Procedure}
\label{app:overall_training_procedure}

Algorithm~\ref{alg:app_overall_training} takes the training images, pretrained Context Encoder, Target Encoder, Predictor, and initial spherical mask layout $\mathcal C$ as input. Each mask retains its identity and fixed angular radius $\rho$, with an initial target-patch union of $B=267$. The output is the trained EMA Target Encoder.

\noindent\textbf{Parameters:} $T=15{,}000$ effective batches, difficulty-field publication interval $P_f=60$, mask movement interval $P_m=3$. Each effective batch contains 8 images, 114 Context Tokens, and four Target Views with 90 prediction slots each.

\begin{algorithm}[!htbp]
    \caption{JEPA Training with a Shared Difficulty Field}
    \label{alg:app_overall_training}
    \small
    \algtext*{EndIf}
    \algtext*{EndFor}
    \begin{algorithmic}[1]
        \State Initialize difficulty memory $\mathcal M$, published state $\mathcal P$, and recent layout history $\mathcal L$
        \State Initialize persistent waypoints and stagnation counters
        \For{$t=1,\ldots,T$}
            \State Sample the current effective batch using the fixed-seed per-epoch shuffled data order
            \State $\Omega\gets\operatorname{RasterUnion}(\mathcal C)$
            \State Construct four Target Views covering all patches in $\Omega$
            \State Sample 114 Context positions per image from $\Omega$'s complement
            \State Perform JEPA forward and gradient accumulation and retain detached prediction errors
            \State Merge duplicate prediction-slot errors at each patch to obtain patch-level difficulty observations
            \State Perform optimizer and EMA Target Encoder updates
            \State Update $\mathcal M$ using the collected observations (index $t-1$)
            \If{$t\bmod P_f=0$}
                \State $\mathcal P\gets$ Publish shared difficulty statistics
            \EndIf
            \If{$t\bmod P_m=0$ \textbf{and} $t<T$}
                \State $V\gets$ Construct movement queries from $\mathcal M$ and $\mathcal P$
                \State $(\mathcal C,\mathcal L,\text{waypoints})\gets\operatorname{ShiftCaps}($\phantomsection\label{line:app_shift_caps}
                \Statex \hspace{\algorithmicindent}%
                    $\mathcal C,\mathcal L,\text{waypoints},V,t/P_m-1)$
            \EndIf
        \EndFor
        \State \Return EMA Target Encoder
    \end{algorithmic}
\end{algorithm}

Each effective batch consists of four accumulated physical batches, each containing two images, and corresponds to one optimizer update. The mask layout remains fixed throughout gradient accumulation. The original JEPA loss is computed over all 360 prediction slots, including overlapping slots across Target Views. When publication and movement coincide, publication is performed first. The first mask movement occurs after the third effective batch, and the first shared difficulty field is published after the 60th effective batch. Appendix~\ref{app:python_implementation} gives the key Python routines used by \texttt{ShiftCaps}.

\subsection{Budget-Preserving Spherical Mask Motion}
\label{app:budget_preserving_motion}

In Appendix~\ref{app:overall_training_procedure}, line~\ref{line:app_shift_caps} of Algorithm~\ref{alg:app_overall_training} calls ShiftCaps to update spherical mask centers while preserving the fixed budget of unique target patches. The difficulty and exploration directions follow Eqs.~\eqref{eq:difficulty_direction} and~\eqref{eq:exploration_direction} of the main paper, respectively. Their fusion follows Eq.~\eqref{eq:direction_fusion}, and the spherical position update follows Eq.~\eqref{eq:spherical_motion}. We provide the additional implementation details of waypoint selection, candidate search, and budget preservation below.

\subsubsection{Exploration-score-guided Waypoint Selection}
\label{app:waypoint_selection}

For each mask $j$, we consider all 512 ERP patch centers $\{\mathbf r_i\}_{i=1}^{512}$ as candidate exploration targets. Following Eq.~\eqref{eq:exploration_score} of the main paper, the exploration score of each candidate is computed as
\begin{equation}
    E_{t,j}(\mathbf r_i)=\lambda_{t,j}\overline H_t(\mathbf r_i)
        +(1-\lambda_{t,j})\overline Q_t(\mathbf r_i),
    \label{eq:app_waypoint_score}
\end{equation}
where $\overline H_t$ and $\overline Q_t$ are the spherical area-weighted scores defined in Appendix~\ref{app:exploration_field_details}, and $\lambda_{t,j}$ is the mask-specific exploration mixing coefficient after reliability adjustment.

To avoid selecting candidates too close to the current mask center, we define their spherical distance as
\[
    \theta_i(\mathbf c_j)=d_{\mathbb S^2}(\mathbf c_j,\mathbf r_i)
    =\arccos(\mathbf c_j^\top\mathbf r_i),
\]
and retain only candidates satisfying
\[
    \theta_i(\mathbf c_j)\geq\max\!\left(1.2\rho,\frac{\pi}{18}\right).
\]

Let $\mathcal I_j$ denote the eligible candidate set and
\[
    E_{\max,j}=\max_{i\in\mathcal I_j}E_{t,j}(\mathbf r_i).
\]
To favor candidates with higher exploration scores while retaining stochasticity, we construct the following sampling distribution:
\begin{equation}
    \begin{aligned}
        \widetilde\pi_{i,j}={}&a_i\exp\!\biggl[
            \xi_{\mathrm{wp}}\bigl(E_{t,j}(\mathbf r_i)-E_{\max,j}\bigr)\\
            &{}-\frac{\theta_i(\mathbf c_j)}{\pi/3}\biggr],\\
        \pi_{i,j}={}&\frac{\widetilde\pi_{i,j}}
            {\displaystyle\sum_{\ell\in\mathcal I_j}\widetilde\pi_{\ell,j}},
            \qquad i\in\mathcal I_j,
    \end{aligned}
    \label{eq:app_waypoint_probability}
\end{equation}
where $a_i$ is the spherical area of candidate patch $i$, and $\xi_{\mathrm{wp}}$ controls the sensitivity to exploration scores. The exploration score provides the primary selection preference, while spherical distance and patch area serve as auxiliary corrections.

The waypoint is then sampled from this distribution and set to the corresponding spherical patch center:
\begin{equation}
    i^\star\sim\operatorname{Categorical}\!\left(
        \{\pi_{i,j}\}_{i\in\mathcal I_j}\right),
    \qquad \mathbf p^{\mathrm{wp}}_{t,j}=\mathbf r_{i^\star}.
    \label{eq:app_waypoint_sample}
\end{equation}

Each mask maintains its waypoint across movement steps. A new waypoint is sampled when the current waypoint is uninitialized, within $5^\circ$ of the current mask center, associated with a normalized historical observation count $n_i(t)\geq3$, or when progress toward the waypoint remains below $0.5^\circ$ for four consecutive movement steps. Otherwise, the existing waypoint is retained.

\subsubsection{Candidate Movement and Budget Constraint}
\label{app:direction_fusion_candidate_movement}
\label{app:budget_constraint_acceptance}

For each mask, we first obtain the exploration direction $\mathbf u_E(\mathbf c_j)$ and difficulty direction $\mathbf u_D(\mathbf c_j)$ following Eqs.~\eqref{eq:exploration_direction} and~\eqref{eq:difficulty_direction} of the main paper, respectively. Their fusion uses the reliability-adjusted weights in Eq.~\eqref{eq:direction_fusion}. We use the resulting direction $\mathbf u_j$ to update the mask center through the spherical exponential map in Eq.~\eqref{eq:spherical_motion}.

The maximum angular step is determined by the fixed mask radius $\rho$:
\[
    A_0=12\frac{4\pi}{512},\qquad A(\rho)=2\pi(1-\cos\rho),
\]
\begin{equation}
    \eta_{\max}=\min\!\left(18^\circ,\,14^\circ\sqrt{\frac{A_0}{A(\rho)}}\right).
    \label{eq:app_maximum_angular_step}
\end{equation}

The full configuration does not use gradient-based step-size acceleration. Each mask attempts at most 16 candidate movements. The first follows the fused direction with the full angular step. Subsequent candidates perturb the direction within the tangent plane:
\[
    \begin{aligned}
        \phi_r&=\begin{cases}
            0,&r=0,\\
            \mathcal U(-\pi/6,\pi/6),&r>0,
        \end{cases}\\
        \mathbf v_r&=\cos\phi_r\,\mathbf u_j+\sin\phi_r(\mathbf c_j\times\mathbf u_j),\\
        \eta_r&=\eta_{\max}[1,0.75,0.5,0.25]_{r\bmod 4}.
    \end{aligned}
\]
Each candidate center is obtained using Eq.~\eqref{eq:spherical_motion} of the main paper:
\[
    \mathbf c'_j=\operatorname{Exp}_{\mathbf c_j}(\eta_r\mathbf v_r).
\]
For each candidate center, we rasterize the spherical mask using the original angular radius $\rho$, producing the target-patch set
\[
    \mathcal T'_j=\left\{i:\arccos\bigl((\mathbf c'_j)^\top\mathbf r_i\bigr)<\rho\right\}.
\]
Let $\mathcal T_{-j}=\bigcup_{\ell\neq j}\mathcal T_\ell$ denote the union of all other current masks. A candidate is accepted only when
\begin{equation}
    \mathcal T'_j\neq\varnothing,\qquad
    \bigl|\mathcal T_{-j}\cup\mathcal T'_j\bigr|=B=267.
    \label{eq:app_budget_acceptance}
\end{equation}
The first valid candidate is immediately accepted before processing the next mask (Appendix~\ref{app:python_move_one_cap}). If all 16 candidates fail, the original mask center and target-patch set are retained. After all masks have been processed, we verify the target-union budget, nonempty coverage, and preservation of the fixed angular radius.

\subsection{Key Python Implementations}
\label{app:python_implementation}

The following NumPy functions implement three steps of the \texttt{ShiftCaps} update in Appendix~\ref{app:budget_preserving_motion}. Angles are in radians. Each row of \texttt{r} is a unit direction to an ERP patch center, and the corresponding entry of \texttt{a} is its spherical area.

\begingroup
\lstset{language=Python,basicstyle=\footnotesize\ttfamily,
    keywordstyle=\bfseries,columns=fullflexible,keepspaces=true,
    showstringspaces=false,tabsize=4,breaklines=true,aboveskip=3pt,belowskip=4pt}

\subsubsection{Spherical Difficulty Field and Tangent Gradient}
\label{app:python_field_gradient}
At center \texttt{c}, the function returns the field value and its tangent gradient before normalization. The array \texttt{R} stores historical difficulty ranks and marks unobserved locations with \texttt{NaN}. At least one observed rank is required.

\begin{lstlisting}
import numpy as np


def field_gradient(c, r, a, R,
                   sigma=np.deg2rad(15.)):
    c = np.asarray(c, float)
    c = c / np.linalg.norm(c)
    dot = np.clip(r @ c, -1., 1.)
    theta = np.arccos(dot)
    valid = np.isfinite(R)
    assert valid.any()
    y = np.where(valid, R, 0.)
    kernel = np.exp(-theta**2 / (2 * sigma**2))
    w = a * kernel * valid
    Z = w.sum()
    F = (w @ y) / Z
    sine = np.sqrt(np.maximum(1 - dot**2, 0.))
    ratio = np.divide(theta, sine,
                      out=np.ones_like(theta),
                      where=sine > 1e-8)
    ratio[theta > np.pi - 1e-8] = 0.
    coeff = w * (y - F) * ratio / sigma**2
    ambient = (coeff @ r) / Z
    return F, ambient - (ambient @ c) * c
\end{lstlisting}

\subsubsection{Historical Exploration and Recent Coverage}
\label{app:python_exploration}
The function returns the two area-weighted scores $\overline H_t$ and $\overline Q_t$ from Appendix~\ref{app:exploration_field_details} at every candidate patch center. \texttt{N} counts distinct observed images per patch. \texttt{last} is the zero-based batch index of the latest observation, with $-1$ for unobserved patches. The movement index \texttt{k} is zero-based and $K=T/3$. The latest four layouts in \texttt{history} include the current pre-movement layout. \texttt{radii} holds the individual cap radii, and \texttt{rho} is the radius of the candidate cap.

\begin{lstlisting}
def exploration_scores(r, a, N, last, k, K,
                       history, radii, rho):
    age = np.maximum(0, k - last // 3) / K
    h = np.clip((1 / (1 + N / 8) + .25 * age)
                / 1.25, 0., 1.)
    recent = np.asarray(history[-4:])
    centers = recent.reshape(-1, 3)
    alpha = np.tile(radii, len(recent))
    dot = np.clip(r @ centers.T, -1., 1.)
    theta = np.arccos(dot)
    gap = np.maximum(theta - alpha[None], 0.)
    d = gap.min(axis=1)
    A0 = 12 * 4 * np.pi / 512
    rho_Q = np.arccos(1 - A0 / (2 * np.pi))
    q = np.clip(d / rho_Q, 0., 1.)
    dot = np.clip(r @ r.T, -1., 1.)
    inside = np.arccos(dot) < rho
    W = inside * a[None]
    W = W / W.sum(axis=1, keepdims=True)
    return W @ h, W @ q
\end{lstlisting}

\subsubsection{Spherical Motion and Sequential Budget Acceptance}
\label{app:python_move_one_cap}
\texttt{ShiftCaps} calls this function once per cap in its seeded processing order, sharing the random generator \texttt{rng} across calls. The input \texttt{u} is the fused unit tangent direction. The first accepted candidate updates the center array \texttt{C} and Boolean coverage array \texttt{M} in place, so the next cap sees the updated layout. If all 16 trials fail, the original cap is retained.

\begin{lstlisting}
def move_one_cap(j, C, M, radii, r, u, rng,
                 B=267):
    c, rho = C[j].copy(), radii[j]
    other_ids = np.arange(len(radii)) != j
    others = M[other_ids].any(axis=0)
    A0 = 12 * 4 * np.pi / 512
    A = 2 * np.pi * (1 - np.cos(rho))
    step_deg = min(18., 14. * np.sqrt(A0 / A))
    eta_max = np.deg2rad(step_deg)
    scales = (1., .75, .5, .25)
    limit = np.pi / 6
    for trial in range(16):
        phi = (0. if trial == 0 else
               rng.uniform(-limit, limit))
        v = (np.cos(phi) * u
             + np.sin(phi) * np.cross(c, u))
        eta = eta_max * scales[trial % 4]
        candidate = (np.cos(eta) * c
                     + np.sin(eta) * v)
        candidate /= np.linalg.norm(candidate)
        dot = np.clip(r @ candidate, -1., 1.)
        mask = np.arccos(dot) < rho
        union_size = int((others | mask).sum())
        if mask.any() and union_size == B:
            C[j], M[j] = candidate, mask
            return True
    return False
\end{lstlisting}
\endgroup
\section{Experimental Setup and Evaluation Protocols}
\label{app:evaluation_protocols}

This section details the data splits, panoramic post-training setup, frozen-encoder evaluation protocol, and treatment of external pretrained models. The main ablations compare sampling strategies under the same I-JEPA initialization, while the external-model comparisons assess pretrained representations under a common post-training and probing budget.

\begin{table*}[!t]
    \centering
    \caption{Data splits and evaluation protocols for the frozen probes.}
    \label{tab:app_probe_splits}
    \small
    \setlength{\tabcolsep}{2.5pt}
    \renewcommand{\arraystretch}{1.06}
    \begin{tabular}{
        >{\raggedright\arraybackslash}p{\dimexpr0.290\linewidth-2\tabcolsep\relax}
        >{\centering\arraybackslash}p{\dimexpr0.115\linewidth-2\tabcolsep\relax}
        >{\centering\arraybackslash}p{\dimexpr0.170\linewidth-2\tabcolsep\relax}
        >{\centering\arraybackslash}p{\dimexpr0.070\linewidth-2\tabcolsep\relax}
        >{\raggedright\arraybackslash}p{\dimexpr0.355\linewidth-2\tabcolsep\relax}}
        \toprule
        Evaluation task & Probe train & Validation & Test & Evaluation protocol \\
        \midrule
        PanoInfinigen depth & 1,000 & 200 & 200 & Frozen encoder; train a linear depth head \\
        PanoInfinigen surface normals & 1,000 & 200 & 200 & Frozen encoder; train a linear normal head \\
        Stanford2D3D semantic segmentation (13 classes) & 483 & 557 & 373 & Frozen encoder; train a linear semantic head \\
        Stanford2D3D Area 5 depth & No new head & No target-domain selection & 373 & Directly reuse the PanoInfinigen depth head \\
        Stanford2D3D Area 5 surface normals & No new head & No target-domain selection & 373 & Directly reuse the PanoInfinigen normal head \\
        \bottomrule
    \end{tabular}
\end{table*}

\subsection{Datasets and Task Setup}
\label{app:datasets_preprocessing}

Panoramic post-training uses a fixed set of 20,000 unlabeled RGB images from PanoInfinigen. No depth, surface-normal, or semantic annotations are used during self-supervised post-training. All main ablations share the same data list, image order, and random seed. The main paper evaluates depth estimation, surface-normal estimation, and spherical geometry on PanoInfinigen, with cross-dataset depth and normal evaluation on Stanford2D3D. We additionally report a 13-class semantic probe on Stanford2D3D. Table~\ref{tab:app_probe_splits} lists the splits and evaluation protocols.

The 1,000 PanoInfinigen probe-training images are included in the unlabeled post-training pool, and their labels are used only to train the downstream probes.

For Stanford2D3D semantic segmentation, a linear head is trained over the fixed 13-class label space using the predefined training split of 483 images, with checkpoint selection based on mIoU on the predefined validation split of 557 images. Final evaluation uses the 373 Area 5 test images. The encoder remains frozen, and the test split is not used for training or model selection. In contrast, Stanford2D3D depth and normal predictions are obtained by directly transferring the PanoInfinigen heads, without target-domain retraining or head selection. The normal-coordinate convention is fixed.

\subsection{Post-training Configuration for the Main Method and Ablations}
\label{app:post_training_configuration}

The main method and all main ablations are initialized from the same public I-JEPA ViT-H/14 checkpoint, including the Context Encoder, Target Encoder, and Predictor. The input is a full $224\times448$ equirectangular panorama, producing a $16\times32$ token grid with $14\times14$ patches. The original network architecture, attention, positional-encoding treatment, objective, and teacher EMA update are retained. Sampling changes only the spatial distributions of visible Context and prediction targets. Table~\ref{tab:app_ijepa_training_settings} gives the shared training settings.

\begin{table}[!t]
    \centering
    \caption{Shared I-JEPA panoramic post-training configuration.}
    \label{tab:app_ijepa_training_settings}
    \small
    \setlength{\tabcolsep}{2.5pt}
    \renewcommand{\arraystretch}{1.06}
    \begin{tabular}{
        >{\raggedright\arraybackslash}p{\dimexpr0.400\linewidth-2\tabcolsep\relax}
        >{\raggedright\arraybackslash}p{\dimexpr0.600\linewidth-2\tabcolsep\relax}}
        \toprule
        Setting & Value or protocol \\
        \midrule
        Post-training images / epochs & 20,000 / 6 \\
        Optimizer updates & 15,000 \\
        Effective batch size & 8; physical batch size 2 with 4-step gradient accumulation \\
        Random seed & 321 \\
        Optimizer & AdamW, $\beta_1=0.9$, $\beta_2=0.999$ \\
        Learning rate & $1\times10^{-6}$ initial, $1\times10^{-5}$ peak, $1\times10^{-6}$ final \\
        Learning-rate warmup & 1,500 optimizer updates \\
        Weight decay & Cosine schedule from 0.04 to 0.4 \\
        Teacher EMA coefficient & Linear schedule from 0.996 to 1 \\
        Unique targets / visible Context & 267 / 114 tokens \\
        Prediction slots & $4\times90=360$, with overlap allowed across Target Views \\
        Other masked positions & 131 non-target tokens \\
        Mask movement / shared-field publication & Every 3 / 60 effective batches \\
        Intermediate / final evaluation snapshots & EMA encoders at 7,500 / 15,000 updates \\
        \bottomrule
    \end{tabular}
\end{table}

\begin{table*}[!t]
    \centering
    \caption{Main-paper ablation labels, experiment archive keys, and sampling rules.}
    \label{tab:app_ablation_keys}
    \small
    \setlength{\tabcolsep}{2.5pt}
    \renewcommand{\arraystretch}{1.06}
    \begin{tabular}{
        >{\centering\arraybackslash}p{\dimexpr0.085\linewidth-2\tabcolsep\relax}
        >{\raggedright\arraybackslash}p{\dimexpr0.225\linewidth-2\tabcolsep\relax}
        >{\raggedright\arraybackslash}p{\dimexpr0.690\linewidth-2\tabcolsep\relax}}
        \toprule
        Label & Configuration / archive key & Implementation \\
        \midrule
        A & Native rectangular control / A & For each image, four $9\times10$ or $10\times9$ rectangular target blocks are resampled. Conditional sampling ensures that their union contains exactly 267 tokens. The 114 Context tokens are selected by ordered truncation from the rectangular window after removing target positions. \\
        B & Random spherical masks / G & Spherical-cap targets are randomly resampled for each image, without guidance from difficulty, historical exploration, or recent coverage. Target, Context, and prediction-slot budgets match the other configurations. \\
        C & Exploration only / E & Retains the exploration direction derived from historical observations and recent coverage, disables the difficulty direction, and transfers the difficulty weight to exploration. The original stage schedule and bounded spherical movement are retained. \\
        D & Difficulty only / D & Uses the same warmup as Full. Starting from the control after the 60th effective batch, exploration and recent-coverage terms are disabled, while reliable difficulty guidance and validity filtering are retained. The mask stays in place when center confidence is below 0.55 or the effective difficulty direction is unavailable; local candidate steps are bounded by $18^\circ$. \\
        E & Static high-difficulty placement / H & After the first 60 effective batches of warmup and initial difficulty-field estimation, masks are placed at the highest-difficulty regions and remain fixed for the rest of training. \\
        F & Full method / Full & Combines the reliable difficulty direction with the exploration direction derived from historical observations and recent coverage, using the original stage-dependent schedule, reliability gate, and bounded spherical movement. \\
        \bottomrule
    \end{tabular}
\end{table*}

Each effective batch predicts all 267 unique target positions. The overlapping Target Views contribute 360 prediction slots to the original global SmoothL1 loss. The position update in Eq.~\eqref{eq:spherical_motion} of the main paper refers to one mask-movement control operation, which is executed every three effective batches. Throughout movement, mask identities, the fixed angular radius defined in Sec.~3.1, and the unique-target union budget are preserved; candidates violating the budget are rejected. The first movement occurs after the third effective batch, before the first shared difficulty field is published, and is therefore guided by exploration.

The native rectangular control uses a family of rectangular samplers with matched token counts and retains rectangular Context sampling. For spherical methods, Context tokens are sampled from the complement of the target set.

The main results use the final EMA encoder after 15,000 updates. Intermediate snapshots are used only to analyze changes along the same training run.

\subsubsection{Configurations and Labels of the Six Ablations}
\label{app:ablation_configurations}

The main paper labels the six ablations A--F, whereas the original experiment archives retain the internal keys A, G, E, D, H, and Full. Table~\ref{tab:app_ablation_keys} maps the paper labels to the archived configurations. The original keys are retained to preserve traceability of checkpoints, trajectories, and evaluation results.

For C--F, mask identities and the common fixed angular radius $\rho$ are preserved. One movement-control step is performed every three effective batches, and the shared difficulty field is published every 60 effective batches. Each accepted candidate immediately updates the current layout before subsequent masks are checked against the union budget. A and B are resampled for each image and do not use the persistent-mask movement schedule. All configurations use 267 unique targets, 114 visible Context tokens, and 360 prediction slots.

\subsection{Frozen Encoders and Linear Probing}
\label{app:probe_training}

For evaluation, encoders are frozen and switched to inference mode, and dense patch features are extracted in FP32. The six main ablations use the native 1,280-dimensional ViT-H/14 features. For external-model comparisons, lower-dimensional features are zero-padded along the channel dimension to 2,048 dimensions; no trainable projection is added. The two probing protocols use consistent head architectures, initialization, and training budgets within each group and are reported separately.

Depth, surface-normal, and semantic tasks use per-token linear heads with output dimensions of 1, 3, and 13, respectively. Normal predictions are normalized to unit length. The heads are trained with L1, cosine, and cross-entropy losses, respectively. The depth-head bias is initialized to the median valid depth in the probe-training set.

All primary probes are trained for 68 epochs with batch size 16 using AdamW, a learning rate of $8\times10^{-4}$, and weight decay of $10^{-4}$. The depth and normal probes each use 4,284 updates, while the 13-class semantic probe uses 2,108 updates. Checkpoints are selected by validation depth RMSE, mean angular normal error, and semantic mIoU, respectively.

Main results are computed on the native $16\times32$ token grid. Resizing to $224\times448$ is used only for visualization or separately reported interpolation diagnostics.

\subsubsection{Definition of Pre/Post Checkpoints}
\label{app:pre_post_checkpoints}

In the main paper's checkpoint comparisons, Pre (N0) denotes the initialized encoder before panoramic post-training. Post (N20k6) denotes the final encoder after 6 epochs on 20,000 PanoInfinigen images and 15,000 updates. The Pre representations of the original I-JEPA reference and Full use the same public initialization; their Post representations come from the final EMA Target Encoder of the corresponding run. For external models, Pre uses the released pretrained weights, while Post uses the final evaluation encoder from the corresponding post-training run.

Pre and Post encoders are frozen separately, and their task heads are trained independently using the same data splits, head architecture, initialization rule, and 68-epoch budget. Checkpoints are selected using validation data only; the Post head does not reuse the Pre head. After source-domain probing, Stanford2D3D depth and normal evaluation directly reuses the corresponding PanoInfinigen heads, without target-domain retraining or head selection. The 7,500-update EMA snapshot is reported separately as an intermediate training snapshot and is not equivalent to a final model independently trained for $20{,}000\times3$. Frozen reference models with only Pre results are not labeled as having Post results.

\subsection{External Pretrained Encoders and Specialized Panoramic Models}
\label{app:external_encoder_training}

The external self-supervised comparisons include DINOv2-B/14, DINOv2-L/14, DSeq-JEPA-H/14, CAPI-L/14, and an ERP-adapted DMT-JEPA implementation. Each model is initialized from its specified public initialization and post-trained on the same 20,000 source images for 6 epochs, totaling 15,000 updates. The controlled factors are source-image exposures, global input scale, and update budget. Each method retains its native views, masking strategy, and learning objective. External models use a common 2,048-dimensional probing protocol. Table~\ref{tab:app_external_training_settings} gives their post-training hyperparameters.

\begin{table*}[!t]
    \centering
    \caption{Panoramic post-training hyperparameters for external encoders. Learning rates are peak values.}
    \label{tab:app_external_training_settings}
    \small
    \setlength{\tabcolsep}{2.5pt}
    \renewcommand{\arraystretch}{1.06}
    \begin{tabular}{
        >{\raggedright\arraybackslash}p{\dimexpr0.245\linewidth-2\tabcolsep\relax}
        >{\centering\arraybackslash}p{\dimexpr0.135\linewidth-2\tabcolsep\relax}
        >{\raggedright\arraybackslash}p{\dimexpr0.280\linewidth-2\tabcolsep\relax}
        >{\centering\arraybackslash}p{\dimexpr0.090\linewidth-2\tabcolsep\relax}
        >{\centering\arraybackslash}p{\dimexpr0.125\linewidth-2\tabcolsep\relax}
        >{\centering\arraybackslash}p{\dimexpr0.125\linewidth-2\tabcolsep\relax}}
        \toprule
        Method & Backbone LR & Auxiliary module and LR & Warmup steps & EMA & Weight decay \\
        \midrule
        DINOv2-B/L & $1.77\times10^{-6}$ & DINO/iBOT heads: $1.77\times10^{-5}$ & 2,400 & $0.994\rightarrow 1$ & $0.04\rightarrow 0.2$ \\
        DSeq-JEPA-H/14 & $1\times10^{-5}$ & Predictor: $8\times10^{-4}$ & 375 & $0.996\rightarrow 1$ & $0.04\rightarrow 0.4$ \\
        CAPI-L/14 & $1\times10^{-5}$ & Decoder, prediction head, and clustering: $1\times10^{-4}$ & 1,496 & $0.999\rightarrow 1$ & 0.1 \\
        DMT-JEPA (ERP-adapted implementation) & $1\times10^{-5}$ & Aggregation head: $1\times10^{-5}$ & 2,000 & $0.996\rightarrow 1$ & $0.04\rightarrow 0.4$ \\
        \bottomrule
    \end{tabular}
\end{table*}

The listed learning rates are the backbone reference peak rates, to which each method applies its native parameter-group multipliers. The Patch Embedding learning rate is further multiplied by 0.2 for DINOv2 and CAPI, while the CAPI RoPE learning rate is zero. DINOv2 and DMT use AdamW with $\beta=(0.9,0.999)$, whereas CAPI uses $\beta=(0.9,0.95)$.

\paragraph{DINOv2.}
The DINO, iBOT, and KoLeo objectives and EMA teacher are retained, using two $224\times448$ global views and eight $98\times98$ local views. The DINO/iBOT auxiliary heads are reinitialized and trained with the online self-supervised objectives.

\paragraph{DSeq-JEPA.}
The public H/14 encoder is loaded, and a six-layer, 768-dimensional predictor is constructed following the released B configuration and adapted to the backbone feature dimension. The Target Encoder is copied from the initialized encoder. Sequential region prediction and the curriculum are retained, with adaptations to cumulative Context, hidden tokens, and batch/mask indexing. Rectangular regions are computed on a $16\times32$ grid.

\paragraph{CAPI.}
The released encoder, decoder, prediction head, online clustering objective, and native InverseBlock sampling are retained. Each global view contains 180 visible and 332 masked positions, with 16 positions selected for scoring from the masked set. Online clustering prototypes are initialized from the effective weights of the released prediction head. The official configuration's crops and flips are retained.

\paragraph{DMT-JEPA (ERP-adapted implementation).}
The Context Encoder, Target Encoder, and Predictor are initialized from public I-JEPA-H/14 weights, while the additional aggregation head is initialized following the released procedure. This is an ERP adaptation using the DMT objective, not continued training from an independent official DMT pretrained checkpoint. Neighborhoods are constructed on a $3\times3$ ERP grid with horizontal wrap-around and vertical out-of-bound positions excluded; the four neighbors with the highest cosine similarity are selected. The released SmoothL1 objective is used, with separate EMA updates for the encoder and aggregation head. Downstream evaluation uses only EMA encoder features.

\begin{table*}[!t]
    \centering
    \caption{Initialization, input representations, and optimization of the supervised panoramic baselines.}
    \label{tab:app_supervised_baseline_settings}
    \small
    \setlength{\tabcolsep}{2.5pt}
    \renewcommand{\arraystretch}{1.06}
    \begin{tabular}{
        >{\raggedright\arraybackslash}p{\dimexpr0.150\linewidth-2\tabcolsep\relax}
        >{\raggedright\arraybackslash}p{\dimexpr0.300\linewidth-2\tabcolsep\relax}
        >{\raggedright\arraybackslash}p{\dimexpr0.360\linewidth-2\tabcolsep\relax}
        >{\raggedright\arraybackslash}p{\dimexpr0.190\linewidth-2\tabcolsep\relax}}
        \toprule
        Model & Initialization & Input and native mechanism & Optimization \\
        \midrule
        UniFuse-R18 & ImageNet ResNet-18 initialization for both branches; newly initialized fusion and decoder & $512\times1024$ ERP and cubemap, CEE fusion, masked BerHu & Adam, constant LR $1\times10^{-4}$ \\
        Elite360D-R18 & ImageNet ResNet-18 initialization for ERP branch; newly initialized ICO branch, fusion, and decoder & $512\times1024$ ERP and icosahedral sampling, depth and gradient BerHu & Adam, constant LR $1\times10^{-4}$ \\
        SphereUFormer & Entire network randomly initialized & Rank-7 spherical-vertex input, 163,842 nodes, spherical attention and depth BerHu & Adam, constant LR $1\times10^{-4}$ \\
        BiFuse++ & ImageNet ResNet-34 initialization for both branches; newly initialized fusion and decoder & $512\times1024$ ERP and cubemap, bidirectional fusion, Reverse Huber & Adam, constant LR $3\times10^{-4}$ \\
        \bottomrule
    \end{tabular}
\end{table*}

\subsubsection{V-JEPA 2.1 and Supervised Panoramic Baselines}
\label{app:specialized_baseline_setup}

V-JEPA 2.1-B/16 is included as a general JEPA reference adapted for dense tasks such as depth estimation and semantic segmentation, rather than as a panorama-specific model. We use its publicly released distilled weights and EMA encoder without panoramic post-training. It is not included in the $20{,}000\times6$ panoramic post-training group because the corresponding panoramic video supervision is unavailable. The single-frame interface takes a $224\times448$ input. Its native $14\times28$ patch features are aligned to $16\times32$ using the existing periodic bilinear mapping, and the 768-dimensional channels are zero-padded to 2,048 dimensions. The probing architecture, data splits, and training budget are kept consistent with the other external models; the native grid and feature interpolation are disclosed separately.

The supervised panoramic baselines are UniFuse-R18~\cite{jiang2021unifuse}, Elite360D-R18~\cite{ai2024elite360d}, SphereUFormer~\cite{benny2025sphereuformer}, and BiFuse++~\cite{wang2023bifusepp}. All four are trained on the same 20,000 source images for 6 epochs (15,000 updates), with an effective batch size of 8 and random seed 321. They use ground-truth depth labels from the training images while retaining their native supervised objectives and panoramic projection architectures. Table~\ref{tab:app_supervised_baseline_settings} summarizes their configurations.

These runs do not load pretrained panoramic checkpoints. SphereUFormer is the only model initialized entirely from random weights; the others use general-purpose visual initialization. Training uses FP32 and physical batch size 8, with no gradient accumulation or weight decay. The native depth-supervision range is limited to 10 m; the unified frozen-probe evaluation range follows Sec.~\ref{app:evaluation_metrics}.

After training, we use the final model at epoch 6, freeze its feature network, and train the common 2,048-dimensional linear probe. UniFuse uses \texttt{fusion\_5} features, Elite360D uses the \texttt{EI\_Fusion} bottleneck, and BiFuse++ uses \texttt{f4} fused features. SphereUFormer uses its final encoder features, which are interpolated back to the ERP grid using three nearest neighbors on the unit sphere. The native depth decoders of these specialized models are not used as the common linear probes. This comparison matches the source-image and epoch budgets, but differs in supervision, initialization, input pixel count, model size, and computational cost. Table~\ref{tab:app_external_pretrained_specialized_models} in Appendix~\ref{app:external_pretrained_specialized_models} reports the downstream results.

\subsection{Evaluation Metrics and Spherical Geometry}
\label{app:evaluation_metrics}

We report AbsRel, RMSE, and $\delta_1$ for depth; mean angular error for surface normals; and global-confusion-matrix mIoU for semantic segmentation. Depth and normal metrics are computed over valid locations per image and then averaged across images with valid support. Semantic mIoU is computed from the accumulated test-set confusion matrix. Regions without valid support are not assigned zero error.

The six ablations and regional geometry tables primarily report Raw RMSE. Standard AbsRel, $\delta_1$, and clipped RMSE use the depth range $[0.001,75]$ m. The standard depth table for external models uses clipped RMSE, whereas the geometric-region table uses Raw RMSE. Table captions and column headers specify the corresponding protocol; the two RMSE variants are not combined in a single ranking. Additional yaw-diagnostic rows are excluded from the original-orientation main metrics.

\subsubsection{Depth Metrics}
\label{app:depth_metrics}
\label{app:downstream_evaluation}

For image $x$, let $p$ denote the raw depth prediction, $d$ the ground-truth depth, and $m$ the fixed validity mask. The valid set $\mathcal V_x$ contains locations where $m=1$, the ground-truth depth is finite, and $0<d<75$ m. When depth labels are aggregated to $16\times32$, valid raw pixels are area-averaged; a token is evaluated only if its valid-coverage fraction is at least 0.5. Invalid tokens are not assigned zero. All raw predictions must be finite; anomalous predictions cannot be excluded to reduce the error. Standard metrics use the clipped prediction $\tilde p=\operatorname{clip}(p,0.001,75)$, while ground-truth depth is not clipped:

\begingroup
\allowdisplaybreaks[4]
\begin{align*}
\mathrm{AbsRel}_x&=\frac{1}{|\mathcal V_x|}\sum_{i\in\mathcal V_x}\frac{|\tilde p_i-d_i|}{d_i},\\
\mathrm{RMSE}_x&=\sqrt{\frac{1}{|\mathcal V_x|}\sum_{i\in\mathcal V_x}(\tilde p_i-d_i)^2},\\
\delta_{1,x}&=\frac{1}{|\mathcal V_x|}\sum_{i\in\mathcal V_x}\mathbf1\!\left[\max\!\left(\frac{\tilde p_i}{d_i},\frac{d_i}{\tilde p_i}\right)<1.25\right],\\
\mathrm{RawRMSE}_x&=\sqrt{\frac{1}{|\mathcal V_x|}\sum_{i\in\mathcal V_x}(p_i-d_i)^2}.
\end{align*}
\endgroup

Dataset-level results are the arithmetic mean of the per-image metrics. RMSE is computed by taking the square root within each image and then averaging across images, rather than pooling all test tokens before taking the square root. $\delta_1$ is multiplied by 100 and reported as a percentage; changes are reported in percentage points. Standard metrics do not use additional spherical-area weighting within each image; area-weighted diagnostics are reported separately and do not replace the main metrics. No median scaling, least-squares scale alignment, or prediction fitting based on test ground truth is performed.

\subsubsection{Seam and Latitude-region Metrics}
\label{app:spherical_evaluation}

\paragraph{Seam continuity.}
For rows with valid values in both the first and last columns, we measure the residual between the predicted boundary change and the corresponding ground-truth boundary change. Depth LRCE is defined as:

\[
\begin{aligned}
\operatorname{LRCE}={}&\frac{1}{|\mathcal V_s|}\sum_{r\in\mathcal V_s}
    \Bigl|\bigl(\hat d_{r,0}-\hat d_{r,W-1}\bigr)\\
    &\hspace{4em}{}-\bigl(d_{r,0}-d_{r,W-1}\bigr)\Bigr|.
\end{aligned}
\]

Here, $\mathcal V_s$ contains rows in an image where ground-truth depth is valid at both boundary columns, and $W=32$. Depth LRCE uses unclipped predictions, is first averaged over valid rows, and is then averaged across valid images. For surface normals, we use unit vectors under the fixed coordinate convention. Let $\alpha(\mathbf u,\mathbf v)=(180/\pi)\arccos(\operatorname{clip}(\mathbf u^\top\mathbf v,-1,1))$, and let $\mathcal V_s^n$ contain rows with valid normals at both boundary columns. The two GT-corrected seam metrics are:

\[
\begin{aligned}
\mathrm{SeamAngle}_x
  &=\frac{1}{|\mathcal V_s^n|}\sum_{r\in\mathcal V_s^n}
    \Bigl|\alpha(\hat{\mathbf n}_{r,0},\hat{\mathbf n}_{r,W-1})\\
  &\hspace{5em}{}-\alpha(\mathbf n_{r,0},\mathbf n_{r,W-1})\Bigr|,\\[2pt]
\mathrm{SeamVectorL2}_x
  &=\frac{1}{|\mathcal V_s^n|}\sum_{r\in\mathcal V_s^n}
    \Bigl\|\bigl(\hat{\mathbf n}_{r,0}-\hat{\mathbf n}_{r,W-1}\bigr)\\
  &\hspace{5em}{}-\bigl(\mathbf n_{r,0}-\mathbf n_{r,W-1}\bigr)\Bigr\|_2 .
\end{aligned}
\]

Both metrics are computed per image and then averaged across valid images. SeamAngle is measured in degrees, while SeamVectorL2 is a dimensionless vector residual. GT correction compares the predicted boundary change with the true boundary change, allowing the scene itself to contain genuine boundary differences; it neither fits predictions to ground truth nor merely measures the angle between the two boundary predictions. Empty support is treated as missing and is not included as zero error.

\paragraph{High-latitude and polar regions.}
Regions are defined by the absolute latitude of each token center: low latitude $[0^\circ,30^\circ)$, mid latitude $[30^\circ,60^\circ)$, high latitude $[60^\circ,90^\circ)$, and polar $[75^\circ,90^\circ)$. The polar region is a subset of the high-latitude region. We report depth Raw RMSE and mean normal angular error for each region, together with valid-image counts, valid-token counts, and separate northern/southern results. Depth is further divided into $[0,1)$, $[1,2)$, $[2,5)$, $[5,10)$, and $[10,75)$ m bins to distinguish spatial-region effects from distance-range effects.

\subsubsection{Stanford2D3D Cross-dataset Evaluation}
\label{app:cross_dataset_evaluation}

We evaluate cross-dataset generalization on the fixed Area 5 test split of Stanford2D3D, containing 373 images. The encoder and depth/normal probes trained on PanoInfinigen are kept frozen and directly transferred to the target dataset, without retraining, fine-tuning, test-time rotation, or scale alignment. We report the same nine metrics defined in Secs.~\ref{app:depth_metrics}--\ref{app:spherical_evaluation}, including depth and surface-normal errors, their high-latitude and polar subsets, and seam-consistency metrics. Input orientation, normal-coordinate conventions, and valid-label masks remain fixed throughout evaluation.

Normal MAE uses the directed angle $\alpha(\hat{\mathbf n},\mathbf n)$, without taking the absolute value of the dot product or flipping normals per image to reduce error. All nine metrics are lower-is-better and are computed per image before averaging across valid images. Latitude is determined from the token-row center: $\varphi_r=90^\circ-180^\circ(r+0.5)/16$. The high-latitude region contains the three northernmost and three southernmost rows of the 16-row grid; the polar region contains the outermost row in each hemisphere. The polar region is included in the high-latitude region, so the two are not disjoint. For each metric, we retain the number of valid images and the supporting token/seam-row counts; we do not assume that every region has valid support in all 373 images.

\subsection{Training-dynamics Metrics for Figure 4}
\label{app:training_dynamics_metrics}

Figure~\ref{fig:ablation_qualitative}(b--d) of the main paper reports prediction error, spherical-cap overlap, and target-set renewal, respectively. Training progress is computed as the number of effective optimizer updates divided by 15,000. The curves come from a single training seed; no across-seed error bars are reported, and sampling dynamics are not treated as direct measures of downstream accuracy.

\paragraph{(b) Cosine prediction error on a fixed diagnostic input.}
The diagnostic pool consists of the first four panoramas in the fixed training-data list. Their Context/Target layouts are fixed before training and kept identical across methods and training stages. Figure~\ref{fig:ablation_qualitative}(b) shows the second panorama. Independent diagnostic forward passes are performed at 0, 3,750, 7,500, 11,250, and 15,000 optimizer updates. For each target token, repeated prediction slots are averaged first, followed by averaging over the 267 unique target tokens:

\[
\varepsilon_t(x)=\frac{1}{267}\sum_{i\in\mathcal T_x}
\frac{1}{m_i}\sum_{s\in\mathcal S_i}
\left[1-\cos(\hat{\mathbf z}_{t,x,s},\mathbf z_{t,x,i})\right].
\]

Here, $\mathcal S_i$ is the set of prediction slots mapped to target location $i$, and $m_i$ is its cardinality. Target features are obtained from the EMA encoder at the corresponding checkpoint. The diagnostic forward pass does not update the model or controller memory. The panorama belongs to the training set, not a held-out test set, and the EMA target representation changes with each method's training. Connecting the five measured points is for visualization only and does not indicate additional measurements. The displayed example was selected after training from the four diagnostic panoramas as the one with the largest Full-versus-exploration error-reduction advantage over the fixed 50\%--100\% training interval. It is therefore an illustrative, post-hoc selected example and does not establish a general late-stage learning-rate advantage.

\paragraph{(c) Within-layout spherical-cap overlap.}
A layout contains $K$ spherical caps $C_j$, all with the same fixed angular radius $\rho$. Let $A$ denote area on the unit sphere. The redundant-coverage ratio is defined as:

\[
\mathrm{Overlap}(t)=100\left(1-
\frac{A(\bigcup_{j=1}^{K}C_j(t))}
{K\,2\pi(1-\cos\rho)}\right).
\]

The persistent layout contains 36 spherical caps, all using the same fixed angular radius $\rho$ defined in Sec.~3.1 and held constant throughout training. The denominator uses the exact cap area. The numerator is estimated using 8,192 equal-area Fibonacci samples on the sphere. A layout is evaluated every 30 training batches, and the plotted curve averages non-overlapping 300-batch windows. No additional fitting or smoothing is applied.

\paragraph{(d) Target-set renewal.}
Let $\mathcal T_{k-1}$ and $\mathcal T_k$ denote the unique target sets immediately before and after movement step $k$, respectively. We define:

\[
\mathrm{Renewal}(k)=|\mathcal T_k\setminus\mathcal T_{k-1}|.
\]

Because the number of unique targets is fixed at 267 per step, the number of newly added targets equals the number removed and is also half the size of the symmetric difference between the two sets. One movement-control step is performed every three effective batches, yielding 4,999 actual movement rounds. Failed moves or moves that leave the union unchanged are counted as zero; the average is not computed only over successful moves. The curve uses the same non-overlapping 300-batch windows, and its vertical axis reports the number of newly added target tokens per round, not a percentage.
\section{Additional Experiments}
\label{app:additional_experiments}

Appendix~\ref{app:additional_experiments} presents additional quantitative experiments and ablation studies. Extended full-resolution qualitative visualizations are provided in Appendix~\ref{app:visualizations}.

\subsection{Reliability Gate Ablation and Activation Statistics}
\label{app:reliability_gate_ablation}

To evaluate the effect of reliability gating on dynamic mask movement, we compare the full method with a variant that removes the reliability gate. Both configurations retain the exploration mechanism and differ only in whether difficulty guidance is adjusted according to its estimated reliability.

\begin{table}[!t]
    \centering
    \caption{Reliability gate ablation results.}
    \label{tab:app_reliability_gate_ablation}
    \footnotesize
    \setlength{\tabcolsep}{1.5pt}
    \renewcommand{\arraystretch}{1.12}
    \begin{tabular}{
        m{\dimexpr.23\linewidth-2\tabcolsep\relax}
        >{\centering\arraybackslash}m{\dimexpr.16\linewidth-2\tabcolsep\relax}
        >{\centering\arraybackslash}m{\dimexpr.20\linewidth-2\tabcolsep\relax}
        >{\centering\arraybackslash}m{\dimexpr.18\linewidth-2\tabcolsep\relax}
        >{\centering\arraybackslash}m{\dimexpr.23\linewidth-2\tabcolsep\relax}}
        \toprule
        & & \multicolumn{2}{c}{PanoInfinigen} & Stanford2D3D \\
        \cmidrule(lr){3-4}\cmidrule(lr){5-5}
        Configuration & \shortstack{Reliability\\gate}
        & \shortstack{Depth\\raw RMSE$\downarrow$}
        & \shortstack{Normal\\MAE$\downarrow$}
        & \shortstack{Depth\\raw RMSE$\downarrow$} \\
        \midrule
        \rowcolor{yellow!40}
        Full & Enabled & \textbf{0.3637} & $\mathbf{14.77}^{\circ}$ & \textbf{1.0903} \\
        Full w/o Gate & Disabled & 0.3818 & $15.47^{\circ}$ & 1.2040 \\
        \bottomrule
    \end{tabular}
\end{table}

Removing the reliability gate increases PanoInfinigen depth RMSE from 0.3637 to 0.3818 and normal MAE from $14.77^\circ$ to $15.47^\circ$ (Table~\ref{tab:app_reliability_gate_ablation}). Stanford2D3D depth RMSE also increases from 1.0903 to 1.2040. These results indicate that reliability gating improves source-domain geometric representations and cross-dataset depth transfer.

\paragraph{Gate Activation Statistics.}
We further analyze the activation of the reliability gate across spherical masks during training. Under the $20{,}000\times6$ setting, a total of 179,964 mask movement decisions are made. Table~\ref{tab:app_gate_activation_statistics} summarizes low-confidence gate activations during the first 60 training batches and after batch 60.

\begin{table}[!t]
    \centering
    \caption{Reliability gate activation statistics during training.}
    \label{tab:app_gate_activation_statistics}
    \footnotesize
    \setlength{\tabcolsep}{2pt}
    \renewcommand{\arraystretch}{1.12}
    \begin{tabular}{
        m{\dimexpr.38\linewidth-2\tabcolsep\relax}
        >{\raggedleft\arraybackslash}m{\dimexpr.40\linewidth-2\tabcolsep\relax}
        >{\raggedleft\arraybackslash}m{\dimexpr.22\linewidth-2\tabcolsep\relax}}
        \toprule
        Training stage & \shortstack[r]{Low-confidence\\activations / decisions}
        & \shortstack[r]{Activation\\rate} \\
        \midrule
        First 60 batches & 684 / 720 & 95.00\% \\
        After the 60th batch & 13,300 / 179,244 & 7.42\% \\
        \bottomrule
    \end{tabular}
\end{table}

Before the first shared difficulty field is published, insufficient historical observations are available to provide reliable difficulty guidance, resulting in frequent gate activation. As cross-image observations accumulate, the shared difficulty field gradually develops, and the low-confidence gate activation rate decreases to 7.42\% in subsequent mask movements.

This trend shows that the reliability gate dynamically adjusts difficulty guidance according to the support of historical difficulty estimates. Exploration is relied upon more heavily during early training, while difficulty guidance is retained in a larger proportion of movement decisions as the shared field becomes more established. This observation is also consistent with the cross-image spatial difficulty consistency analyzed in Appendix~\ref{app:difficulty_rotations}, further supporting the use of cross-image historical aggregation to construct the shared difficulty field.

\subsection{Additional Ablation on Static Placement and Dynamic Mask Relocation}
\label{app:static_dynamic_ablation}
\label{app:further_ablations}

To further investigate the necessity of gradually shifting the mask during training, we design a greedy dynamic placement strategy based on the current shared difficulty field and compare it with the static high-difficulty placement (E) and the full method (F) presented in the main paper.

\begin{table}[!t]
    \centering
    \caption{Mask relocation ablation. MAE is surface normal error in degrees. Best results are bold.}
    \label{tab:app_static_dynamic_ablation}
    \small
    \setlength{\tabcolsep}{1.5pt}
    \renewcommand{\arraystretch}{1.0}
    \begin{tabular}{
        m{\dimexpr.43\linewidth-2\tabcolsep\relax}
        >{\centering\arraybackslash}m{\dimexpr.145\linewidth-2\tabcolsep\relax}
        >{\centering\arraybackslash}m{\dimexpr.145\linewidth-2\tabcolsep\relax}
        >{\centering\arraybackslash}m{\dimexpr.145\linewidth-2\tabcolsep\relax}
        >{\centering\arraybackslash}m{\dimexpr.135\linewidth-2\tabcolsep\relax}}
        \toprule
        Method & AbsRel$\downarrow$ & RMSE$\downarrow$ & $\delta_1$ (\%)$\uparrow$ & MAE$\downarrow$ \\
        \midrule
        Static hard placement (E) & 0.3823 & 0.5842 & 60.50 & $20.44^{\circ}$ \\
        Greedy difficulty relocation & 0.3710 & 0.5765 & 60.93 & $19.62^{\circ}$ \\
        \rowcolor{yellow!40}
        \textbf{Full method (F)} & \textbf{0.2776} & \textbf{0.3637} & \textbf{73.57} & $\mathbf{14.77}^{\circ}$ \\
        \bottomrule
    \end{tabular}
\end{table}

\begin{table*}[!t]
    \centering
    \caption{Panoramic model comparison. V-JEPA 2.1-B/16 uses its public dense-task-adapted weights. Depth RMSE is in meters, normal MAE in degrees, and semantic mIoU in percent. Best results are bold.}
    \label{tab:app_external_pretrained_specialized_models}
    \small
    \setlength{\tabcolsep}{2.5pt}
    \renewcommand{\arraystretch}{1.0}
    \begin{tabular}{
        m{\dimexpr.22\textwidth-2\tabcolsep\relax}
        m{\dimexpr.31\textwidth-2\tabcolsep\relax}
        >{\centering\arraybackslash}m{\dimexpr.15\textwidth-2\tabcolsep\relax}
        >{\centering\arraybackslash}m{\dimexpr.15\textwidth-2\tabcolsep\relax}
        >{\centering\arraybackslash}m{\dimexpr.17\textwidth-2\tabcolsep\relax}}
        \toprule
        Model & Panoramic training & Depth RMSE$\downarrow$ & Normal MAE$\downarrow$ & Semantic mIoU$\uparrow$ \\
        \midrule
        V-JEPA 2.1-B/16 & No panoramic post-training & 0.3679 & $16.45^{\circ}$ & \textbf{42.26\%} \\
        \midrule
        UniFuse-R18 & Depth supervision, $20\mathrm{K}\times6$ & 0.2932 & $28.35^{\circ}$ & 27.07\% \\
        Elite360D-R18 & Depth supervision, $20\mathrm{K}\times6$ & 0.6811 & $43.39^{\circ}$ & 7.43\% \\
        SphereUFormer & Depth supervision, $20\mathrm{K}\times6$ & 0.4172 & $31.31^{\circ}$ & 23.51\% \\
        BiFuse++ & Depth supervision, $20\mathrm{K}\times6$ & \textbf{0.2666} & $29.50^{\circ}$ & 17.77\% \\
        \midrule
        Original I-JEPA & Unlabeled post-training, $20\mathrm{K}\times6$ & 0.4861 & $21.84^{\circ}$ & 30.56\% \\
        \rowcolor{yellow!40}
        \textbf{SphereShift-JEPA (Ours)} & Unlabeled post-training, $20\mathrm{K}\times6$ & 0.3637 & $\mathbf{14.77}^{\circ}$ & 33.57\% \\
        \bottomrule
    \end{tabular}
\end{table*}

\begin{table*}[!t]
    \centering
    \caption[Original I-JEPA and SphereShift-JEPA under matched panoramic post-training budgets.]{Original I-JEPA and SphereShift-JEPA under matched panoramic post-training budgets. Each pair reads original I-JEPA $\rightarrow$ SphereShift-JEPA. Both methods are post-trained using the image count, epoch count, and optimizer updates listed in that row. Stanford2D3D evaluation directly transfers the depth probe trained on PanoInfinigen without target-domain retraining or fine-tuning.}
    \label{tab:app_post_training_scale}
    \small
    \setlength{\tabcolsep}{4pt}
    \renewcommand{\arraystretch}{1.15}
    \begin{tabular}{
        m{\dimexpr.11\textwidth-2\tabcolsep\relax}
        >{\raggedleft\arraybackslash}m{\dimexpr.09\textwidth-2\tabcolsep\relax}
        >{\centering\arraybackslash}m{\dimexpr.20\textwidth-2\tabcolsep\relax}
        >{\centering\arraybackslash}m{\dimexpr.20\textwidth-2\tabcolsep\relax}
        >{\centering\arraybackslash}m{\dimexpr.20\textwidth-2\tabcolsep\relax}
        >{\centering\arraybackslash}m{\dimexpr.20\textwidth-2\tabcolsep\relax}}
        \toprule
        \shortstack[l]{Images $\times$\\Epochs} & Updates
        & \shortstack{Pano Depth\\RMSE $\downarrow$}
        & \shortstack{Normal\\MAE $\downarrow$}
        & \shortstack{Semantic\\mIoU $\uparrow$}
        & \shortstack{Stanford Depth\\RMSE $\downarrow$} \\
        \midrule
        $5\mathrm{K}\times3$ & 1,875
        & $0.4725\rightarrow\mathbf{0.4155}$
        & $18.43^{\circ}\rightarrow\mathbf{15.55}^{\circ}$
        & $32.51\%\rightarrow\mathbf{34.51}\%$
        & $1.0983\rightarrow\mathbf{0.9799}$ \\
        $20\mathrm{K}\times3$ & 7,500
        & $0.4724\rightarrow\mathbf{0.4082}$
        & $20.15^{\circ}\rightarrow\mathbf{15.40}^{\circ}$
        & $31.02\%\rightarrow\mathbf{34.10}\%$
        & $1.2539\rightarrow\mathbf{1.0971}$ \\
        $20\mathrm{K}\times6$ & 15,000
        & $0.4861\rightarrow\mathbf{0.3637}$
        & $21.84^{\circ}\rightarrow\mathbf{14.77}^{\circ}$
        & $30.56\%\rightarrow\mathbf{33.57}\%$
        & $1.1539\rightarrow\mathbf{1.0903}$ \\
        \bottomrule
    \end{tabular}
\end{table*}

Specifically, instead of computing a gradient-based movement direction, the greedy strategy directly searches 2,048 candidate positions generated through Fibonacci sampling on the sphere every three training batches. It selects the position that maximizes the sum of difficulty scores over the patches covered by the candidate mask. The mask is relocated only when this position yields a higher difficulty score than its current placement; otherwise, its position remains unchanged. The results are summarized in Table~\ref{tab:app_static_dynamic_ablation}.

As shown in Table~\ref{tab:app_static_dynamic_ablation}, greedy dynamic placement provides only marginal improvements over static placement and remains substantially inferior to the full method. This indicates that allowing masks to continuously adjust their positions according to the current difficulty field does not automatically lead to effective target selection. Simply pursuing positions with the highest current difficulty scores remains insufficient to fully exploit the evolving spatial distribution of prediction difficulty throughout training.

These results highlight the benefits of progressively shifting spherical masks through the joint guidance of exploration and prediction difficulty.

\subsection{External Pretrained and Specialized Panoramic Models}
\label{app:external_pretrained_specialized_models}
\label{app:additional_encoders}
\label{app:specialized_panoramic_models}

Using the probing protocols in Appendix~\ref{app:probe_training}, we compare SphereShift-JEPA and the original I-JEPA with V-JEPA 2.1-B/16 and the four supervised panoramic models described in Appendix~\ref{app:specialized_baseline_setup}.

\paragraph{Comparison Results.}
Table~\ref{tab:app_external_pretrained_specialized_models} summarizes the results across panoramic depth estimation, surface normal prediction, and semantic segmentation.

SphereShift-JEPA achieves the best surface normal prediction performance among all compared models, with an MAE of $14.77^{\circ}$. It also achieves a depth RMSE of 0.3637, slightly outperforming the dense-task-adapted V-JEPA 2.1, although UniFuse-R18 and BiFuse++ obtain lower errors. For semantic segmentation, SphereShift-JEPA improves over the original I-JEPA from 30.56\% to 33.57\%, while V-JEPA 2.1 retains the strongest performance.

These comparisons highlight the effectiveness of spherical self-supervised post-training in improving panoramic geometric representations. In particular, despite using no panoramic depth or surface normal annotations during post-training, SphereShift-JEPA achieves the strongest surface normal performance and competitive depth and semantic results. Compared with the original I-JEPA under the same unlabeled panoramic post-training budget, our method further improves all three downstream metrics.

\subsection{Post-training Scale Ablation}
\label{app:data_scale_ablations}

At each of three panoramic post-training budgets, we train both the original I-JEPA and SphereShift-JEPA to compare their performance at the same data scale and training duration. The configurations include 5,000 images for 3 epochs, 20,000 images for 3 epochs, and 20,000 images for 6 epochs, corresponding to 1,875, 7,500, and 15,000 optimizer updates, respectively. All configurations use the same pretrained I-JEPA initialization and evaluation protocols.

SphereShift-JEPA outperforms the original I-JEPA on all four metrics at each matched budget (Table~\ref{tab:app_post_training_scale}). Across budgets, SphereShift-JEPA achieves its lowest PanoInfinigen depth RMSE and normal MAE at $20\mathrm{K}\times6$, while its highest semantic mIoU and lowest Stanford2D3D depth RMSE occur at $5\mathrm{K}\times3$.

\subsection{Training Efficiency and Computational Overhead}
\label{app:training_efficiency_overhead}

We evaluate the additional computational overhead introduced by SphereShift-JEPA by comparing its training cost with the original I-JEPA under identical hardware configurations. Both methods are trained on a single NVIDIA A100 GPU with 40~GB memory (Table~\ref{tab:app_computational_overhead}).

\begin{table}[!t]
    \centering
    \caption{Training cost on one NVIDIA A100 (40\,GB).}
    \label{tab:app_computational_overhead}
    \small
    \setlength{\tabcolsep}{1.5pt}
    \renewcommand{\arraystretch}{1.0}
    \begin{tabular}{
        m{\dimexpr.45\linewidth-2\tabcolsep\relax}
        >{\centering\arraybackslash}m{\dimexpr.20\linewidth-2\tabcolsep\relax}
        >{\centering\arraybackslash}m{\dimexpr.35\linewidth-2\tabcolsep\relax}}
        \toprule
        Method & Time (h)$\downarrow$ & Peak memory (GiB)$\downarrow$ \\
        \midrule
        Original I-JEPA & 6.28 & 14.42 \\
        \rowcolor{yellow!40}
        \textbf{SphereShift-JEPA (Full)} & 6.36 & 14.42 \\
        \bottomrule
    \end{tabular}
\end{table}

\begingroup\widowpenalty=10000
Despite introducing spherical mask construction, difficulty-field estimation, exploration, and reliability control, SphereShift-JEPA increases training time by only 0.08 GPU-hours (approximately 1.27\%) compared with the original I-JEPA. Peak GPU memory usage remains unchanged at 14.42 GiB. These results demonstrate that the proposed masking mechanisms introduce negligible additional computational overhead while improving panoramic representations.\par
\endgroup
\subsection{Robustness Across Random Seeds}
\label{app:random_seed_robustness}

To evaluate the stability of SphereShift-JEPA, we conduct experiments with three random seeds under the same training and evaluation protocols. Table~\ref{tab:app_random_seed_robustness} reports the mean and standard deviation across the three runs.

\begin{table}[!t]
    \centering
    \caption{Geometric performance of SphereShift-JEPA across three random seeds.}
    \label{tab:app_random_seed_robustness}
    \small
    \begin{tabular}{@{}lr@{}}
        \toprule
        Metric & Mean $\pm$ Std \\
        \midrule
        Pano Depth RMSE $\downarrow$ & $0.3687 \pm 0.0153$ \\
        Pano Normal MAE $\downarrow$ & $15.01^\circ \pm 0.422^\circ$ \\
        Stanford Depth RMSE $\downarrow$ & $1.1101 \pm 0.0317$ \\
        \bottomrule
    \end{tabular}
\end{table}

The relatively small standard deviations across all three metrics indicate that SphereShift-JEPA achieves consistent geometric performance across different random seeds, including cross-dataset depth evaluation.

\section{Cross-Image Consistency of Panoramic Prediction Difficulty}
\label{app:difficulty_consistency}

\subsection{Longitudinal Difficulty Structure Beyond Latitude-Dependent Bias}
\label{app:longitudinal_difficulty_structure}

\begin{figure*}[!t]
    \centering
    \includegraphics[width=\textwidth]{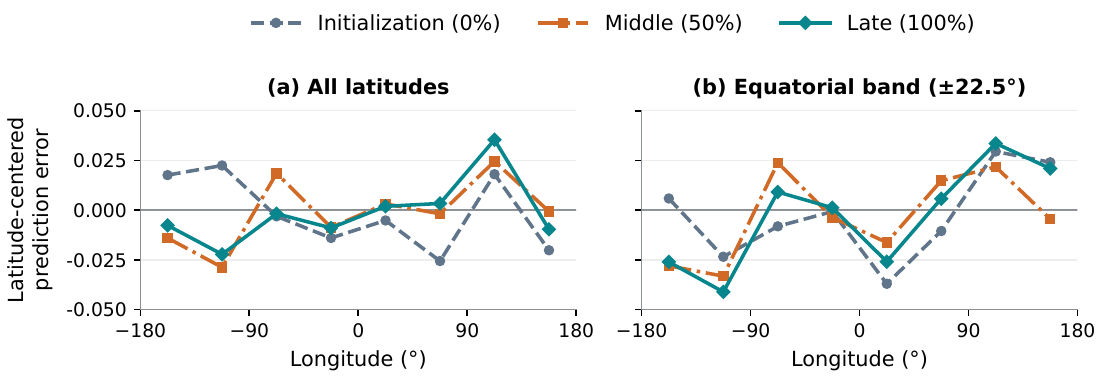}
    \caption{\textbf{Longitudinal difficulty beyond latitude averages.} Curves use raw prediction--target cosine errors from the same four fixed-probe panoramas at updates 0, 7,500, and 15,000 of the random-spherical-mask baseline (B). Each image's observed mean at each latitude is subtracted before aggregation. The resulting residuals are averaged in $45^\circ$ longitude bins with $\cos\phi$ weights, over (a) all latitudes and (b) only the equatorial band. Positive values indicate higher error than the corresponding image-and-latitude mean. The zero line is the prediction of a latitude-only error model after this centering. All stages use identical observed positions and weights. Lines connect bin means and are descriptive, not confidence intervals.}
    \label{fig:app_longitude_stages}
\end{figure*}

To examine whether the shared difficulty structure merely reflects the inherent prediction challenges of high-latitude regions caused by spherical distortion, we analyze the longitudinal distribution of prediction errors after removing latitude-dependent effects. Specifically, using independent fixed-probe records from the unguided random-spherical-mask baseline trained for 20,000 images over six epochs, we subtract the mean prediction error across observed longitudes separately for each image and latitude row at each training stage. We then aggregate the resulting latitude-centered residuals into eight $45^\circ$ longitude bins using spherical-area weights. The same four panoramas, spherical targets, and Context regions are evaluated at initialization, 50\%, and 100\% of training, without affecting the sampling controller.

As shown in Fig.~\ref{fig:app_longitude_stages}, the resulting difficulty profiles exhibit clear longitudinal variations even after removing latitude-dependent biases. Importantly, this structure is also evident within the equatorial band ($|\phi|<22.5^\circ$), where high-latitude distortion cannot explain the observed variations. The equatorial peak-to-peak residuals are 0.0665, 0.0570, and 0.0747 at the three training stages, respectively. Moreover, the longitudinal profiles change substantially throughout training: the correlation between the all-latitude profiles at initialization and completion is only 0.101, with their peaks and troughs shifting across longitude. These observations indicate that panoramic prediction difficulty contains spatial structure beyond a fixed latitude-dependent prior, and that this structure evolves as representation learning progresses.
\subsection{Cross-Image Difficulty Aggregation under Longitude and Latitude Rotations}
\label{app:difficulty_rotations}

\begin{figure*}[!t]
    \centering
    \includegraphics[width=\textwidth]{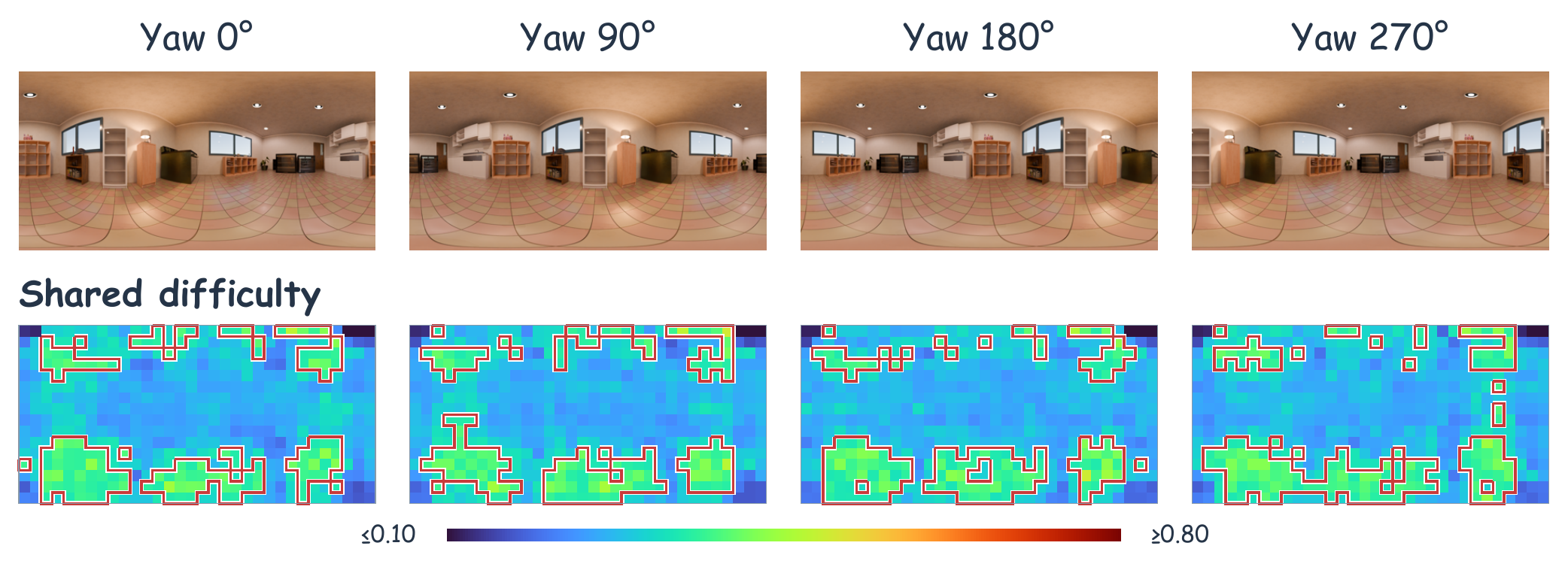}
    \caption{\textbf{Shared difficulty under longitude rotation.} The top row illustrates the corresponding panorama rotations; the bottom row shows the raw mean prediction--target cosine error over 2000 panoramas. The initial I-JEPA context encoder, target encoder, and predictor are frozen. Images, target masks, and context indices are circularly shifted together by integer patch offsets. Red contours select the highest-error 128 of 512 ERP patches independently in each shared map, without spatial smoothing. The common color range is $0.10$--$0.80$. Relative to yaw $0^\circ$, shared hotspot IoUs in fixed ERP coordinates are $0.552$, $0.631$, and $0.580$ for $90^\circ$, $180^\circ$, and $270^\circ$, respectively.}
    \label{fig:app_shared_yaw}
\end{figure*}

\begin{figure*}[!t]
    \centering
    \includegraphics[width=\textwidth]{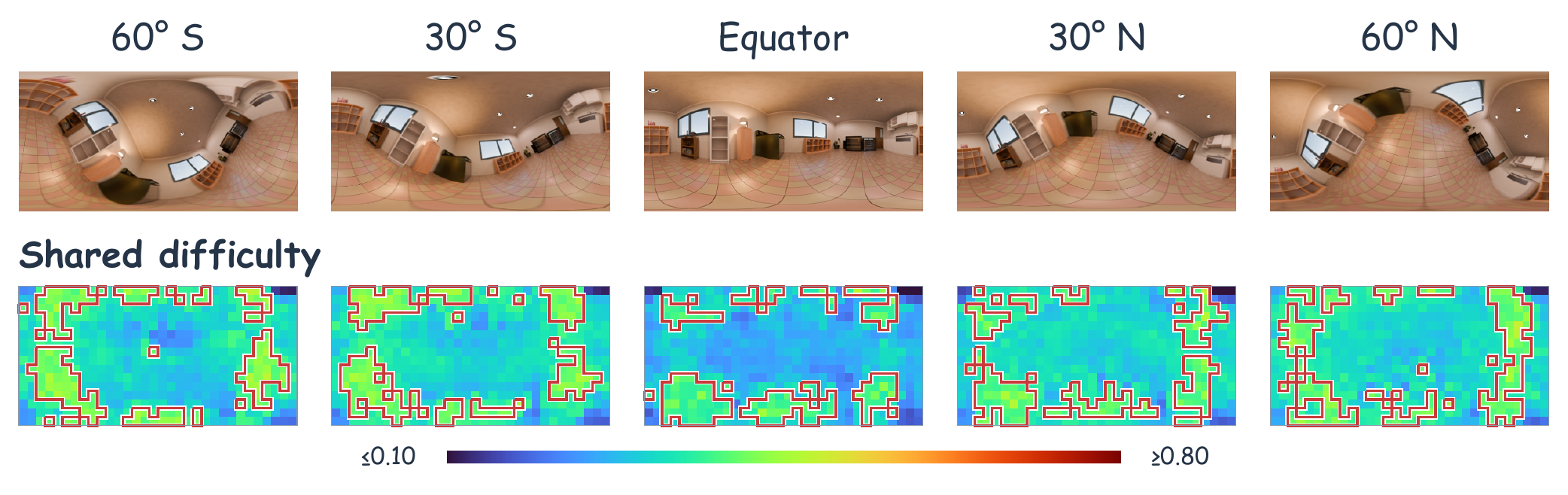}
    \caption{\textbf{Shared difficulty under latitude rotation.} Whole-sphere pitch rotations generate the illustrated panoramas. Shared difficulty averages the recomputed prediction--target cosine errors over 2000 panoramas using the frozen initial I-JEPA model. Target and context masks remain fixed on the ERP grid for this experiment. Red contours mark the highest-error $25\%$ of ERP patches in each aggregate field, with the same color scale as Fig.~\ref{fig:app_shared_yaw}. Relative to the equatorial reference, shared hotspot IoUs are $0.306$, $0.422$, $0.430$, and $0.333$ for $60^\circ$S, $30^\circ$S, $30^\circ$N, and $60^\circ$N, respectively.}
    \label{fig:app_shared_pitch}
\end{figure*}

To examine whether the shared difficulty field captures spatial trends that recur across images, we apply longitude and latitude rotations to different panoramas, recompute the prediction errors, and compare individual difficulty maps with the field aggregated across images. We use the frozen initial I-JEPA model for these experiments and measure difficulty as the cosine distance between predicted and target representations, without updating the model parameters.

For longitude rotations, we circularly shift the image, target, and context together by an integer number of patches to preserve their relative masking pattern. As visualized in Fig.~\ref{fig:app_shared_yaw}, after rotations of $90^\circ$, $180^\circ$, and $270^\circ$, the correlations between the rotated and original aggregate fields are $0.788$, $0.787$, and $0.800$, respectively. In fixed ERP coordinates, the intersection over union (IoU) of the top $25\%$ most difficult patches is $0.552$, $0.631$, and $0.580$, compared with mean per-image IoUs of $0.231$, $0.212$, and $0.229$, respectively. When the 2000 panoramas are split into two disjoint subsets, the difficulty fields aggregated separately over the two subsets have a correlation of $0.909$.

After latitude rotations, the aggregate hotspots likewise show greater consistency than the per-image hotspots (Fig.~\ref{fig:app_shared_pitch}). For rotations of $-60^\circ$, $-30^\circ$, $30^\circ$, and $60^\circ$, aggregate hotspot IoUs are $0.306$, $0.422$, $0.430$, and $0.333$, respectively. The corresponding mean per-image IoUs are $0.194$, $0.202$, $0.214$, and $0.186$.

These results show that cross-image aggregation captures spatial difficulty trends that recur across panoramas and that this shared structure remains relatively consistent under both longitude and latitude rotations.

\subsection{Local Content Relocation and Latitude Rotation of the Same Region}
\label{app:difficulty_relocation}

\begin{figure*}[!tp]
    \centering
    \includegraphics[width=.98\textwidth]{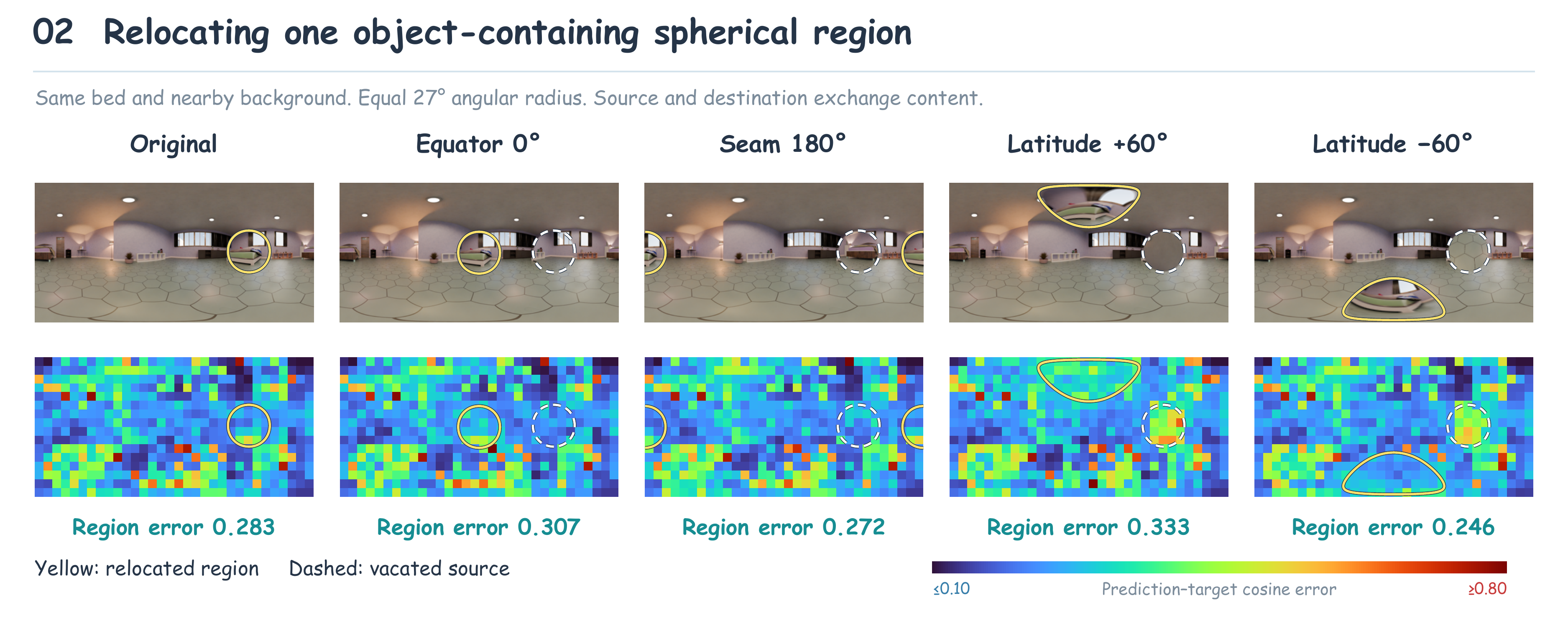}
    \caption{\textbf{Relocating the same bed-containing spherical region.} The bed and nearby background occupy a spherical cap of $27^\circ$ angular radius. The source and destination exchange content through spherical reprojection. Yellow contours track the relocated content, and dashed white contours mark its original site after the exchange. The bottom row shows recomputed prediction--target cosine errors from the frozen initial I-JEPA model using the same spherical mask/context probe bank. Region errors are area-weighted averages over the $25^\circ$ core, excluding the feathered boundary. All heatmaps share the displayed $0.10$--$0.80$ color range.}
    \label{fig:app_bed_relocation}
\par\vspace{3pt}
    \centering
    \includegraphics[width=\textwidth]{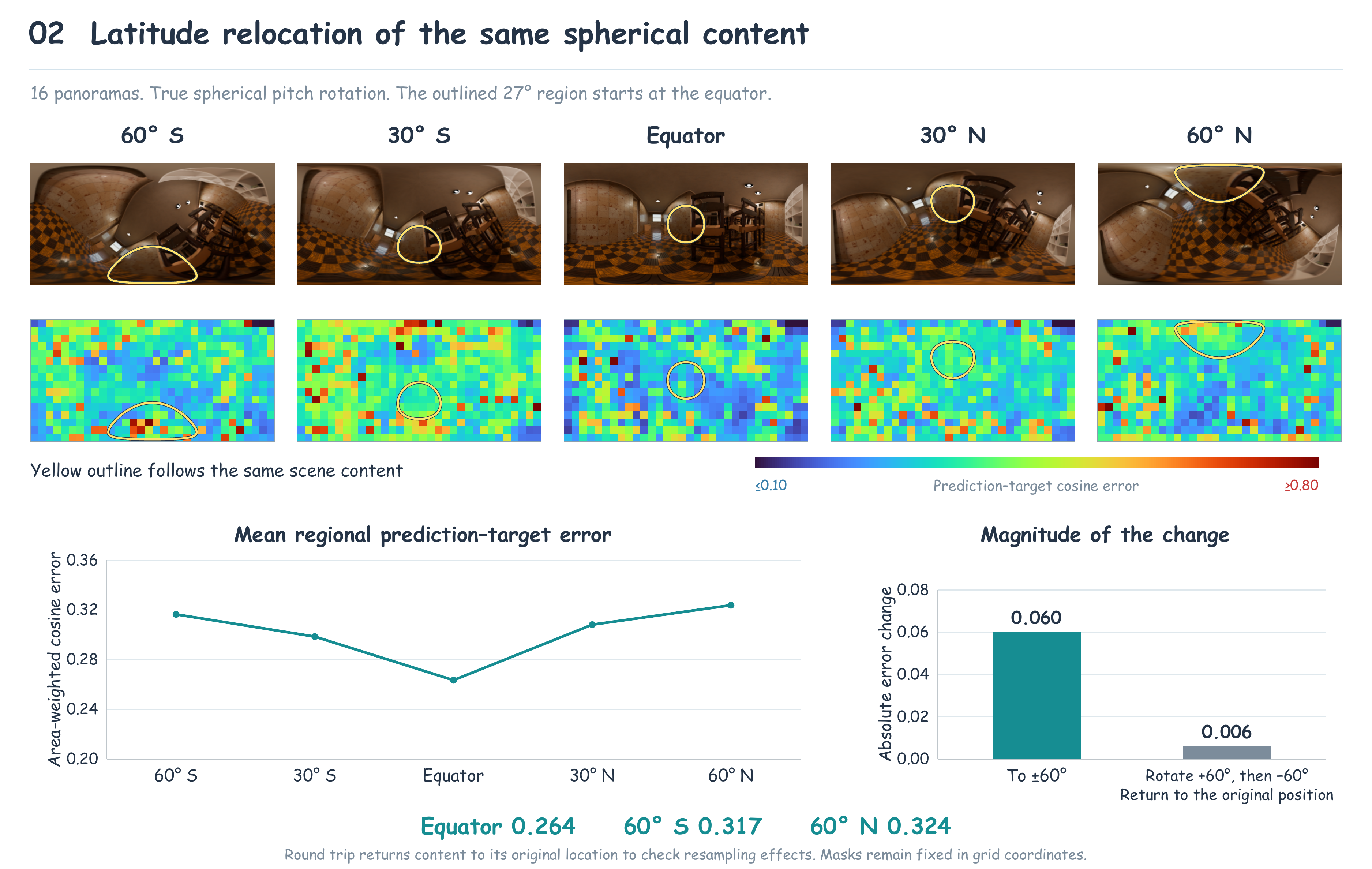}
    \caption{\textbf{Latitude relocation of the same spherical content and return to the original position.} The top rows show a panorama and its recomputed difficulty map at five latitudes, and yellow contours track the same $27^\circ$-radius spherical region. The lower-left curve reports its mean area-weighted prediction--target cosine error across 16 panoramas using the frozen initial I-JEPA model. The lower-right bars compare mean absolute error changes relative to the unrotated input. Relocation to $\pm60^\circ$ yields a change of $0.06030$, averaged over both directions. For the right bar, we rotate by $+60^\circ$ and then by $-60^\circ$, returning the content to its original position. Despite two resampling operations, the change is only $0.00636$. Masks remain fixed in ERP grid coordinates.}
    \label{fig:app_rotation_return_control}
\end{figure*}

We next examine how the prediction difficulty of the same local content changes across spatial positions.

First, we relocate a region containing a bed and its surrounding background to different target positions and recompute the prediction error in that region. Figure~\ref{fig:app_bed_relocation} shows the five placements and their corresponding difficulty maps. Across the five placements, the largest difference in mean regional error is $0.08717$, and the mean absolute change relative to the original position is $0.03031$. This indicates that the prediction difficulty of the same local content depends on its position and the surrounding visible content as well as its semantic category.

We then rotate the entire sphere in latitude to move the same $27^\circ$ spherical region from the equator to different latitudes, tracking its prediction error throughout. Across 16 panoramas, the mean error is $0.26356$ at the equator and rises to $0.31650$ at $60^\circ$S and $0.32386$ at $60^\circ$N.

As a resampling control (Fig.~\ref{fig:app_rotation_return_control}), rotating by $+60^\circ$ and then by $-60^\circ$ to return to the original position produces a mean absolute change of $0.00636$, smaller than the mean absolute change of $0.06030$ for relocation to $60^\circ$S and $60^\circ$N.

Together, the two local analyses show that prediction difficulty for the same content varies with its spherical position, projection characteristics, and surrounding visible context, in addition to its semantics. This further demonstrates the position dependence of panoramic prediction difficulty.

\subsection{Effect of the Contribution of Current Observations on Difficulty Field Updates}
\label{app:difficulty_update_contribution}

To investigate whether the update rate of the difficulty field affects dynamic target selection, we examine the contribution of current observations to the shared difficulty estimate.

We construct a shared difficulty field using an exponential moving average (EMA), update it every batch, and use the latest estimate when moving the masks every three batches. We vary the EMA decay coefficient so that the nominal contribution of the three most recent batches is $3.41\%$, $10\%$, $15\%$, $20\%$, or $30\%$. The $3.41\%$ value comes from the EMA coefficient used in the early experiments and does not represent a separate experiment with a fixed $5\%$ contribution. Because observations are sparse and the estimate is normalized by observation support, the actual contribution averages approximately $5.91\%$ over the currently observed targets.

All experiments use 20,000 images, six epochs, and the same downstream evaluation protocol. For comparison, the original full method updates its observation memory every batch and publishes the shared mean difficulty field every 60 batches.

\begin{table}[!t]
    \centering
    \caption{Geometric representation performance at different contribution levels of current observations.}
    \label{tab:app_difficulty_update_contribution}
    \footnotesize
    \setlength{\tabcolsep}{1.5pt}
    \renewcommand{\arraystretch}{1.12}
    \begin{tabular}{lccccc}
        \toprule
        & \multicolumn{4}{c}{PanoInfinigen} & Stanford2D3D \\
        \cmidrule(lr){2-5}\cmidrule(lr){6-6}
        Configuration & \shortstack{Depth\\raw RMSE$\downarrow$} & AbsRel$\downarrow$
        & \shortstack{$\delta_1$\\(\%)$\uparrow$} & \shortstack{Normal\\MAE$\downarrow$}
        & \shortstack{Depth\\raw RMSE$\downarrow$} \\
        \midrule
        \rowcolor{yellow!40}
        Original Full & \textbf{0.3637} & \textbf{0.2776} & \textbf{73.57} & \textbf{14.77} & 1.09026 \\
        EMA 3.41\% & 0.3897 & 0.2869 & 70.9678 & 15.1279 & 1.0800 \\
        EMA 10\%   & 0.3917 & 0.2835 & 70.7637 & 16.0139 & 1.0328 \\
        EMA 15\%   & 0.4103 & 0.3038 & 67.6934 & 16.4763 & 1.1181 \\
        EMA 20\%   & 0.3973 & 0.2979 & 71.3975 & 15.5969 & \textbf{0.9835} \\
        EMA 30\%   & 0.3828 & 0.2840 & 71.3594 & 15.1737 & 1.0912 \\
        \bottomrule
    \end{tabular}
\end{table}

Table~\ref{tab:app_difficulty_update_contribution} shows no consistent improvement in geometric representation quality as the contribution of current observations increases. Among the EMA settings, $30\%$ yields the lowest source-domain raw depth RMSE, $10\%$ yields the lowest AbsRel, and $20\%$ gives the best $\delta_1$ and Stanford2D3D depth transfer results. The original full method achieves the lowest surface normal MAE.

Source-domain depth RMSE and normal MAE both increase from the $10\%$ to the $15\%$ setting. Depth RMSE then falls from 0.4103 at $15\%$ to 0.3828 at $30\%$. The effect of the contribution of current observations on geometric performance is nonmonotonic and varies by task.

Overall, incorporating current observations more quickly does not necessarily provide more effective difficulty guidance. Updating the difficulty field requires balancing the latest prediction information with accumulated historical observations. Simply increasing the contribution of current observations cannot achieve this balance. These results further indicate that how historical difficulty statistics are organized and updated matters more than update speed alone.
\section{Additional Visualizations}
\label{app:visualizations}

\label{app:qualitative_results}

\begin{figure*}[!p]
    \centering
    \includegraphics[width=\textwidth]{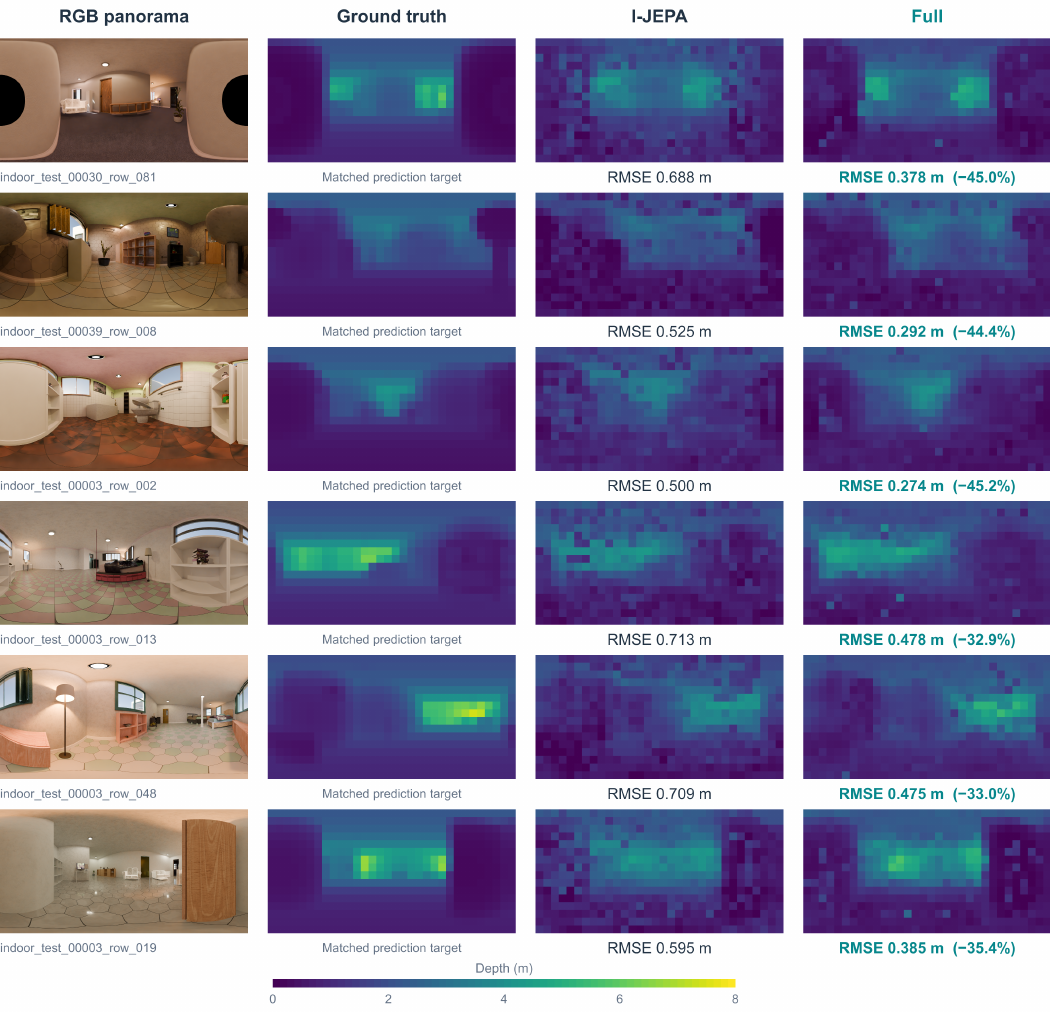}
    \caption{\textbf{Qualitative depth comparison after $20\mathrm{K}\times6$ post-training.} Each row shows an RGB panorama, ground-truth depth, original I-JEPA prediction, and full SphereShift-JEPA prediction. All maps share the same 0--8\,m color scale. RMSE is computed over the full panorama; percentages report the relative reduction from I-JEPA for the corresponding example. The full model produces more coherent depth structure and reduces spurious local predictions.}
    \label{fig:app_depth_qualitative}
\end{figure*}

\begin{figure*}[!p]
    \centering
    \includegraphics[width=\textwidth]{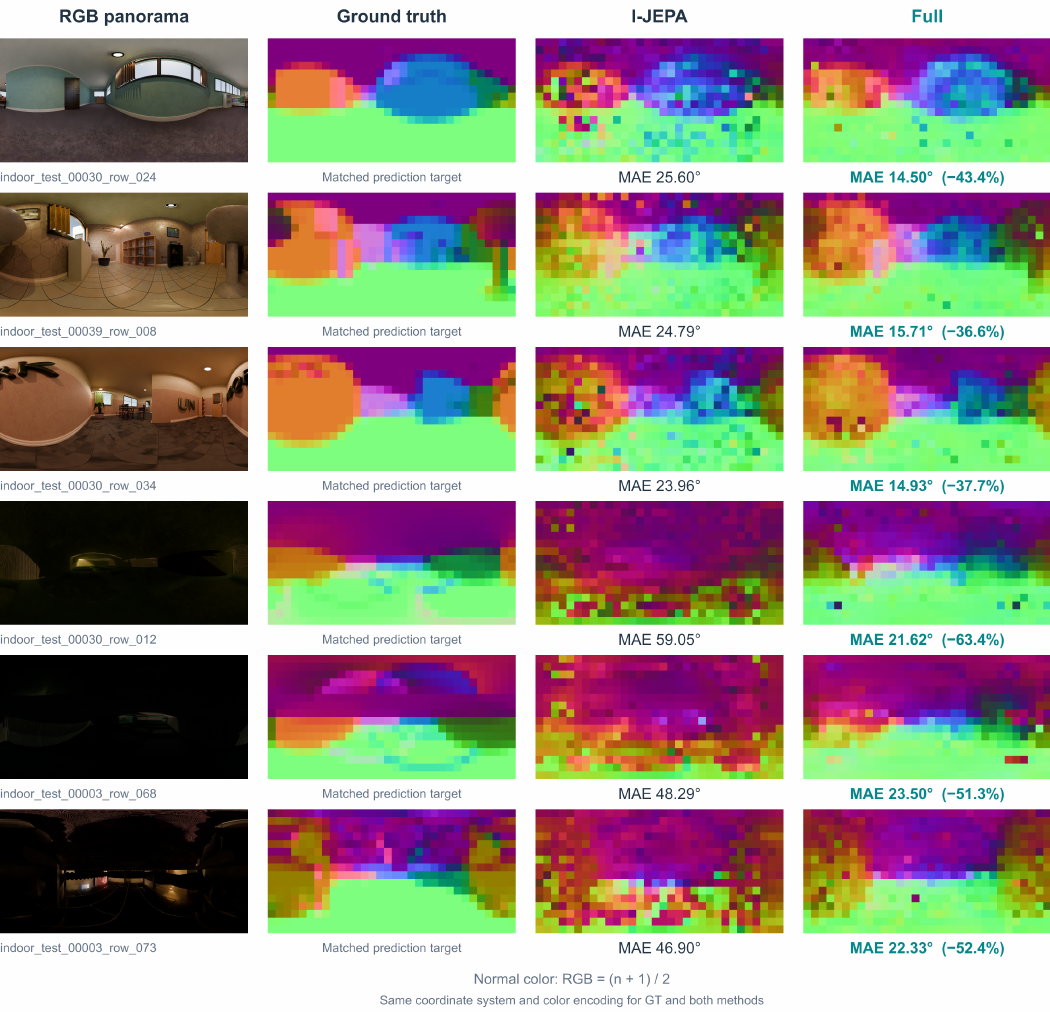}
    \caption{\textbf{Qualitative surface normal comparison after $20\mathrm{K}\times6$ post-training.} Columns follow Fig.~\ref{fig:app_depth_qualitative}. All normal maps use the same coordinate system and RGB encoding, $(\mathbf{n}+1)/2$. MAE is the full-panorama mean angular error in degrees, and percentages indicate its relative reduction from I-JEPA. The full model yields more consistent surface orientations across the selected scenes, including the low-light examples in the last three rows.}
    \label{fig:app_normal_qualitative}
\end{figure*}

We compare the original I-JEPA with the full SphereShift-JEPA model after post-training on 20,000 panoramas for six epochs. Figures~\ref{fig:app_depth_qualitative} and~\ref{fig:app_normal_qualitative} present six selected examples for each task, with RGB inputs, ground truth, and predictions aligned across methods. The full model recovers more coherent depth structure and surface orientations, with fewer isolated prediction errors. The surface normal examples also include low-light scenes, where the full model better preserves the dominant scene geometry.

\begin{figure*}[!p]
    \centering
    \includegraphics[width=\textwidth]{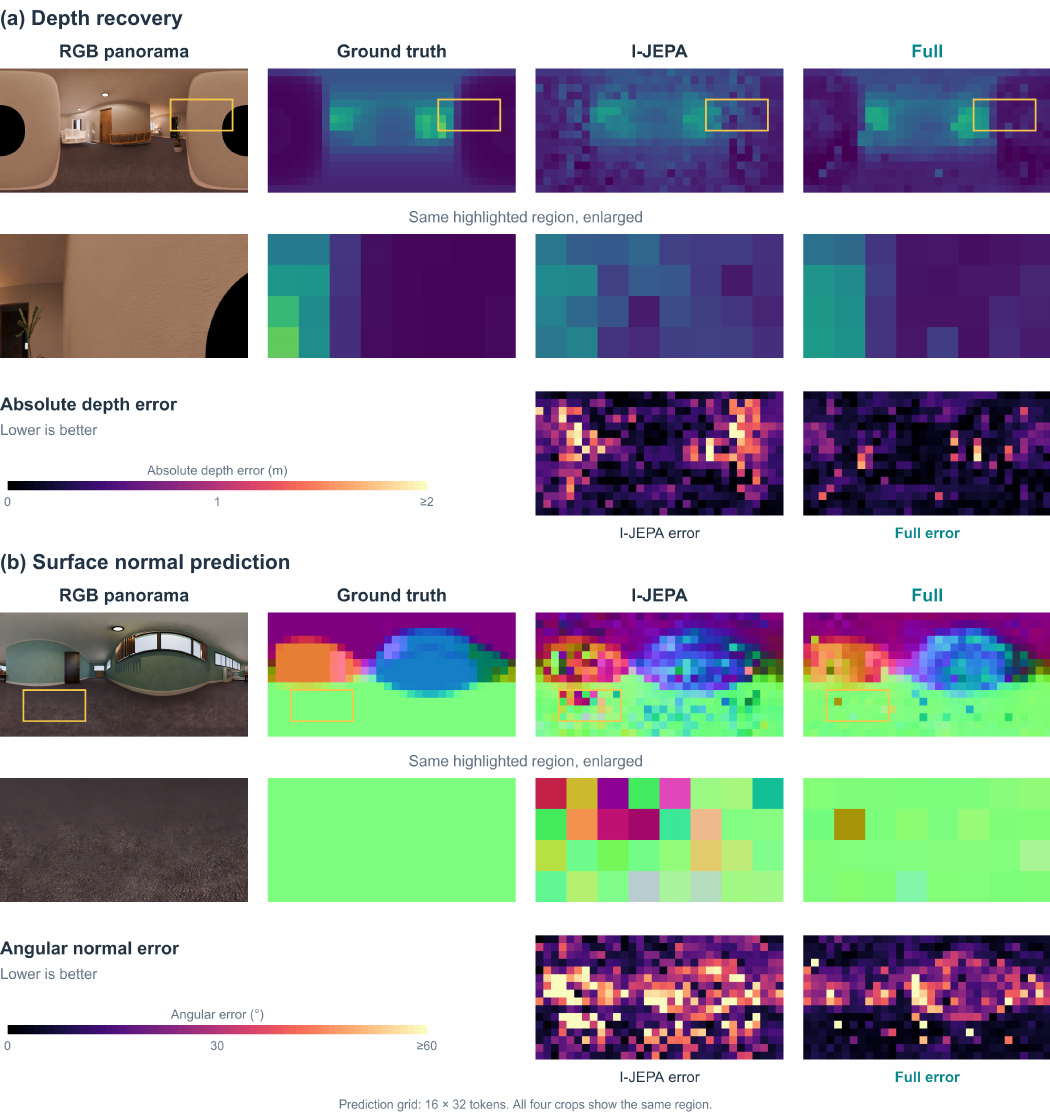}
    \caption{\textbf{Matched-region details and prediction errors.} (a) Depth recovery. (b) Surface normal prediction. Yellow boxes identify the same region in the RGB image, ground truth, and both predictions; the row below enlarges that region. The error maps show full-panorama absolute depth error (0--2\,m) and normal angular error (0--60$^{\circ}$), respectively, with darker colors indicating lower error. Predictions retain their native $16\times32$ token grid and are enlarged without smoothing.}
    \label{fig:app_qualitative_details}
\end{figure*}

Figure~\ref{fig:app_qualitative_details} further compares matched local regions and error maps. The depth example highlights a cleaner transition between near and far surfaces, while the normal example shows more consistent floor orientation. These local comparisons complement the full-panorama predictions and their per-image error measurements.

\subsection*{Code Availability}
\addcontentsline{toc}{subsection}{Code Availability}
The repository includes the spherical mask controller and the I-JEPA post-training code.\\[2pt]\CodeLink

\end{document}